\documentclass[11pt]{article}

\usepackage[preprint]{acl}
\usepackage{times}
\usepackage[utf8]{inputenc} 
\usepackage[T1]{fontenc}    
\usepackage{url}            
\usepackage{booktabs}       
\usepackage{float}          
\usepackage{graphicx}       
\usepackage{amsfonts}       
\usepackage{amsmath}        
\usepackage{nicefrac}       
\usepackage{microtype}      
\usepackage{inconsolata}    
\usepackage{xcolor}         
\usepackage{colortbl}       
\usepackage{caption}        
\usepackage{enumitem}       
\usepackage{lipsum}         
\usepackage{comment}        
\usepackage{tabularx}       
\usepackage{arydshln}       
\usepackage{latexsym}       
\usepackage{multirow}       
\usepackage{makecell}       
\usepackage{tcolorbox}      
\tcbuselibrary{skins}       
\usepackage{xspace}
\usepackage{hyperref}       

\newcommand{\update}[1]{#1}

\newcommand{\methodname}{\textsc{DataSmith}}

\newcommand{\numlanguages}{11}
\newcommand{\numhighresource}{6}
\newcommand{\numlowmidresource}{5}
\newcommand{\numinstancesperlang}{5k}
\newcommand{\numannotations}{100}
\newcommand{\fcmodel}{Kimi-K2.5}
\newcommand{\basemodel}{Gemma 3 12B Instruct}
\newcommand{\judgemodel}{GPT-OSS 120B}
\newcommand{\hfurl}{\url{https://huggingface.co/collections/ljvmiranda921/datasmith}}

\newcommand{\bfu}[1]{\underline{\uppercase{#1}}}

\definecolor{bestcolor}{HTML}{254eff}
\newcommand{\best}[1]{\textbf{\textcolor{bestcolor}{#1}}}

\definecolor{stderrcolor}{HTML}{808080}

\definecolor{ourrowcolor}{HTML}{EAEFFF}

\definecolor{promptboxborder}{HTML}{254eff}
\definecolor{promptboxbody}{HTML}{f8ecda}
\newtcolorbox{promptbox}[1][]{%
    enhanced,
    colback=promptboxbody,
    colframe=promptboxborder,
    colbacktitle=promptboxborder,
    coltitle=white,
    fonttitle=\sffamily\small,
    boxrule=0.6pt,
    arc=2pt,
    left=6pt, right=6pt, top=4pt, bottom=4pt,
    title=#1,
}

\definecolor{chiablue}{HTML}{254eff}
\definecolor{chiacream}{HTML}{f8ecda}

\newcommand{\trajlabel}[1]{\smallskip\noindent{\sffamily\scriptsize\textcolor{black!55}{#1}}\par\vspace{1pt}}

\newtcolorbox{thinkbox}{%
    enhanced,
    colback=chiablue, colframe=chiablue,
    coltext=white,
    fontupper=\footnotesize,
    boxrule=0pt, arc=3pt,
    left=8pt, right=8pt, top=4pt, bottom=4pt,
    before skip=1pt, after skip=5pt,
}

\newtcolorbox{toolcallbox}{%
    enhanced,
    colback=chiacream, colframe=chiablue,
    coltext=chiablue,
    fontupper=\footnotesize\ttfamily,
    boxrule=0.6pt, arc=3pt,
    left=8pt, right=8pt, top=4pt, bottom=4pt,
    before skip=1pt, after skip=5pt,
}

\newtcolorbox{toolresultbox}{%
    enhanced,
    colback=black!6, colframe=black!6,
    coltext=black!65,
    fontupper=\footnotesize,
    boxrule=0pt, arc=3pt,
    left=8pt, right=8pt, top=4pt, bottom=4pt,
    before skip=1pt, after skip=5pt,
}

\newcommand{\huggingface}{\raisebox{-1.5pt}{\includegraphics[height=1.05em]{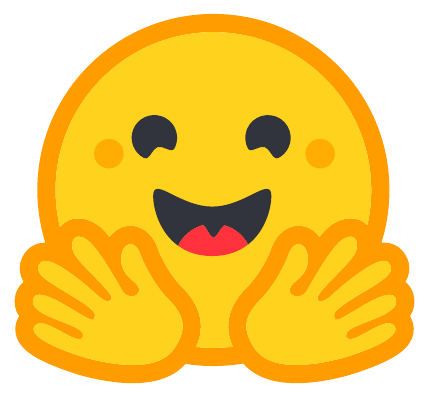}}\xspace}
\newcommand{\github}{\raisebox{-1.5pt}{\includegraphics[height=1.05em]{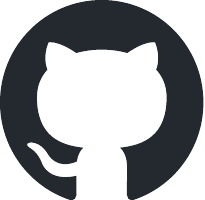}}\xspace}

\title{\methodname{}: Synthesizing Multilingual Instruction-Tuning Data\\with the Help of External Tools}

\author{
Lester James V. Miranda {\normalfont\and}Anna Korhonen \\
Language Technology Lab, University of Cambridge\\
\texttt{\{ljvm2,alk23\}@cam.ac.uk}\\\\
{\small\huggingface{}~~\textbf{Collection}\hspace{0.5em}\href{https://huggingface.co/collections/ljvmiranda921/datasmith}{\texttt{ljvmiranda921/datasmith}}}\quad
{\small\github{}~~\textbf{Code}\hspace{0.5em}\href{https://github.com/ljvmiranda921/datasmith}{\texttt{ljvmiranda921/datasmith}}}
}

\begin{document}
\maketitle
\begin{abstract}
   \update{Synthetic data is becoming increasingly important for post-training multilingual language models (LMs), especially for languages where human-annotated data is scarce.
   However, the benefits of synthetic data are uneven across languages, as data quality depends on the knowledge of the generator LM (the teacher), which is often sparse or unreliable for less-resourced languages.
   In this work, we demonstrate that by equipping the teacher with resources long used in multilingual dataset creation 
   and leveraging its reasoning and tool-calling capabilities, we can improve the quality of synthetic supervised finetuning (SFT) data. 
    }
   We introduce \methodname{}, a framework that treats multilingual data generation as tool-augmented research: given a seed prompt, we instruct a teacher LM to research with tools, \update{and then generate SFT data.}
   \update{These resources include web access, linguistic knowledge bases, and expert systems.}
   \update{Our findings suggest that \methodname{} improves the quality of SFT data across \numlanguages{} languages (6 high-resource, 5 low- to mid-resource).
   Extrinsically, LMs trained on \methodname{}'s output outperform a classic synthetic data pipeline on downstream cultural knowledge, commonsense reasoning, and knowledge-based tasks, with the largest gains in low- to mid-resource languages.
   Intrinsically, native speakers prefer \methodname{}-generated data, rating it higher on instruction following and coherence.}
   Finally, we validate and analyze the tool-use trajectories of \methodname{}, showing that the output SFT examples are grounded and revealing that the teacher invokes more tool calls and leans more on linguistic resources for less-resourced languages.
\end{abstract}

\begin{figure}[t]
    \centering
    \includegraphics[width=\linewidth, trim={0 0 0 0}]{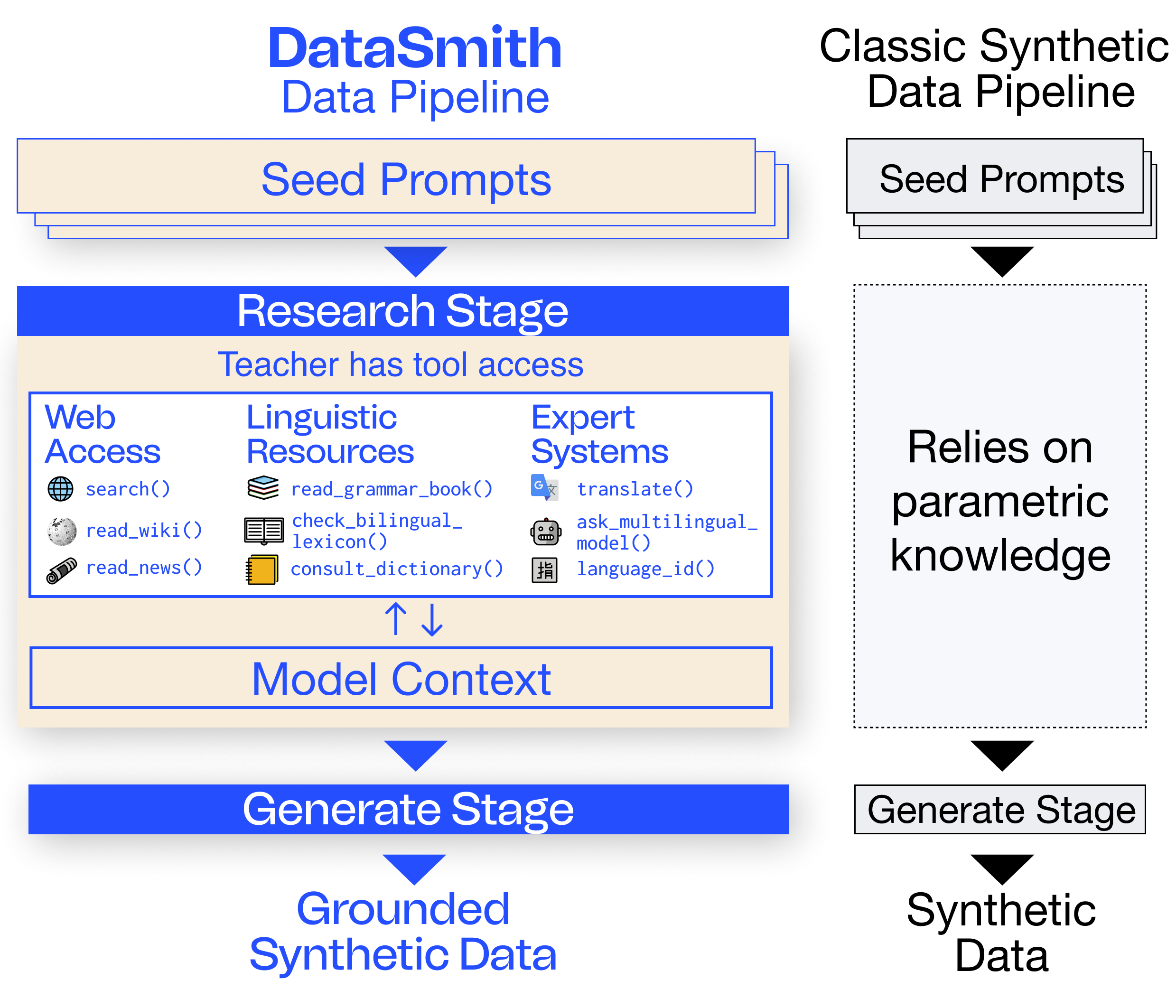}
    \caption{
      \textbf{Overview of the \methodname{} framework.}
      While a {\setlength{\fboxsep}{1.5pt}\colorbox[HTML]{E3E3E3}{classic synthetic data pipeline}} is restricted to its own parametric knowledge when generating data,
      \textcolor{chiablue}{\bfseries\methodname{}} is augmented with external tools such as web access, linguistic resources, and expert systems, grounding the generation process in external knowledge.
    }
    \label{fig:main_figure}
\end{figure}

\addtocontents{toc}{\protect\setcounter{tocdepth}{0}}
\section{Introduction}

Scaling supervision data has become crucial for training multilingual language models (LMs)
that serve non-English and less-resourced languages.
Traditionally, these datasets have been constructed through a range of external tools and resources, including web crawls, linguistic knowledge bases, and specialized models \citep{yu-etal-2022-beyond,wang-etal-2025-bring,pava2026how}.
Lately, synthetic data generation has become a dominant paradigm in this space given its scalability and cost-effectiveness \citep[\textit{inter alia}]{martins2025eurollm9btechnicalreport,hernandez-cano-etal-2026-apertus,aulia2026sealionv48technicalreport}. 
\update{In this approach, we prompt an LM (the teacher) to output training data for supervised finetuning \citep[SFT,][]{ouyang2022traininglanguagemodelsfollow}, which are commonly structured as pairs of natural or simulated user prompts and LM responses.}
\update{However, the benefits of synthetic data are uneven across languages given that its quality depends on the teacher LM's own knowledge, which is often sparse or unreliable for less-resourced languages \citep{anikina-etal-2025-rigorous,miranda2026polyglotteachersevaluatinglanguage}.}

To compensate, prior works have begun grounding synthetic data generation in external resources, for example by generating instructions from Wikipedia articles \citep{koksal-etal-2025-muri,chitale2026updeshsynthesizinggroundedinstruction} or from unstructured documents \citep{lupidi2025source2synthsyntheticdatageneration}.
\update{Yet these grounding strategies rely on a narrow and fixed set of resources chosen by the pipeline designer.
Since the coverage and quality of each resource vary widely across languages \citep{kreutzer-etal-2022-quality,occhini2026artificialintelligencecreatingnew}, relying on such a set risks low-quality data for less-resourced or underserved languages.}

\update{In this work, our goal is to improve the quality of multilingual SFT data for post-training, especially for less-resourced languages.}
To do so, we propose a generalization of these pipelines by leveraging the tool-use and reasoning capabilities of modern LMs.
We introduce \textbf{\methodname{}} (\autoref{fig:main_figure}), a framework for \bfu{s}ynthesizing \bfu{m}ultilingual \bfu{i}nstruction-\bfu{t}uning data with the \bfu{H}elp of external tools, which treats grounded multilingual data generation as tool-augmented research: given a seed prompt, the teacher LM decides which tools to consult for each language and topic, \update{researches with them, and then generates SFT data.}
Specifically, we equip the teacher with tools to
access the web, 
refer to linguistic resources, 
and consult expert systems. 
\update{Using this framework, we synthesize SFT data for \numlanguages{} languages.\footnote{\numhighresource{} high-resource, \numlowmidresource{} low- to mid-resource based on \citet{joshi-etal-2020-state}}

We evaluate the quality of this data in two ways.
Extrinsically, we train instruction-tuned models on it and evaluate them on
knowledge-based \citep[Global MMLU,][]{singh-etal-2025-global},
commonsense reasoning \citep[Global PIQA,][]{chang2025globalpiqaevaluatingphysical},
and cultural benchmarks \citep[CulturalBench,][]{chiu-etal-2025-culturalbench}.
Intrinsically, we ask native speakers to choose between \methodname{}'s data and data from a classic synthetic data pipeline for the same seed prompts.}
Our contributions are as follows:

\begin{itemize}[leftmargin=3mm,itemsep=0mm]
   \item \update{We show that equipping a teacher LM with established multilingual resources through tool calling improves the quality of synthetic SFT data, especially for less-resourced languages.
   Based on this idea, we \textbf{introduce \methodname{} (\S\ref{sec:smith}), a data generation framework for synthesizing high-quality multilingual data}.}

   In both extrinsic and intrinsic evaluations (\S\ref{sec:experiments}), the datasets produced by \methodname{} outperform those from a classic synthetic data generation pipeline driven by \update{the same teacher LM}, as well as a translation-based generation pipeline.
   We observe the largest gains in low- to mid-resource languages, at $+$5.5\,pp over the base model and $+$4.0\,pp over a classic synthetic data pipeline.
   Native-speaker evaluators also prefer \methodname{}-generated data, rating them higher on instruction following and coherence (\S\ref{sec:human_evals}).

   \item We provide \textbf{analyses and insights into the tool-use behavior of LMs} when asked to generate multilingual data (\S\ref{sec:analysis}).
   For example, we find that \methodname{} adapts its tool use to the target language, issuing more tool calls and leaning more on linguistic resources for low- to mid-resource languages than for high-resource ones (\S\ref{sec:tool_use_patterns}).
   We also find that the resulting research trajectories are well-grounded in retrieved evidence across all languages (\S\ref{sec:research_trajectories}).

    \makeatletter
    \ifacl@finalcopy
        \item \update{We \textbf{release the SFT datasets and research trajectories} for all \numlanguages{} languages, and \textbf{open-source \methodname{}} to support further work on multilingual synthetic data generation.}
    \else
        \item \update{We will \textbf{release the SFT datasets and research trajectories} for all \numlanguages{} languages, and \textbf{open-source \methodname{}} to support further work on multilingual synthetic data generation.}
    \fi
    \makeatother
\end{itemize}

\update{More broadly, our results suggest that the resources long used to build multilingual datasets remain valuable in the era of synthetic data, and that modern LMs can put them to use when given the right tools.}

\section{Background}
\label{sec:background}

\paragraph{Multilingual Post-Training Data}
\update{SFT is a common approach to adapt or post-train existing LMs and improve their multilingual capabilities \citep{aryabumi2024aya23openweight,dang2024ayaexpansecombiningresearch}.
The data used for SFT is in the form of prompt-response pairs, where the prompt is a user request or instruction and the response is the desired answer.
A \textit{training example} can also span multiple turns, forming a conversation between a user and an assistant, which is the standard format for training chat models and the one we use in this work.
For multilingual LMs, SFT data can be curated by native speakers \citep{singh-etal-2024-aya}, translated from English \citep{muennighoff-etal-2023-crosslingual,lai-etal-2023-okapi}, or synthesized by prompting another LM \citep{cahyawijaya-etal-2024-cendol,chitale2026updeshsynthesizinggroundedinstruction}.
We are interested in the latter; \citet{miranda2026polyglotteachersevaluatinglanguage} provides a survey of various data generation approaches for multilingual data.
In this work, we borrow terminology from distillation literature \citep{lu2025onpolicydistillation}:
we refer to the LM that synthesizes data as the \textit{teacher}, 
the LM we finetune on this dataset as the \textit{base model},
and the finetuned LM as the \textit{student}.}

\paragraph{Tools for Creating Multilingual Data}
The automatic creation of multilingual datasets typically draws on a range of sources.
Building on prior surveys \citep{yu-etal-2022-beyond,wang-etal-2025-bring,pava2026how}, we group these into three broad categories as shown in \autoref{tab:background_tools} in the Appendix.

\textit{Web} is the most common resource for obtaining text in many languages.
General web search has been used to assemble higher-quality corpora for low-resource languages through tailored crawling \citep{artetxe-etal-2022-corpus} and seeded discovery of educational material \citep{li-etal-2023-transfer}.
Wikipedia is a particularly rich source given its broad multilingual coverage and has been mined for several applications such as cross-lingual name tagging \citep{pan-etal-2017-cross}, parallel sentence construction \citep{schwenk-etal-2021-wikimatrix}, and text retrieval \citep{zhang-etal-2023-miracl}.
News articles are another source, supporting the construction of text summarization datasets \citep{hasan-etal-2021-xl} and fact-checking QA data \citep{hwang2024newsqsmultisourcequestiongeneration,bozkurt-2024-thesis}.

\textit{Linguistic resources} encode knowledge about a language and are especially valuable for low-resource and endangered languages.
Dictionaries have been used, among other things, to prompt LMs for word-level translation \citep{ghazvininejad2023dictionarybasedphraselevelpromptinglarge,lu-etal-2024-chain}.
Bilingual lexicons offer broader language coverage than parallel text and have been used to extend pretrained models to thousands of new languages \citep{wang-etal-2022-expanding,jones-etal-2023-gatitos,yong-etal-2024-lexc}.
Grammar books are the most structured, and recent work has shown that long-context LMs can leverage them to translate languages absent from pretraining \citep{tanzer2024a,hus-anastasopoulos-2024-back}.

\textit{Expert systems} are trained models that perform specific multilingual functions.
Machine translation systems are commonly used to translate English instruction data into target languages \citep{muennighoff-etal-2023-crosslingual,lai-etal-2023-okapi}.
Language ID models filter and label multilingual corpora at scale, with recent systems extending coverage past 1,000 languages \citep{caswell-etal-2020-language,kargaran-etal-2023-glotlid,burchell-etal-2023-open}.
Finally, larger multilingual LMs themselves serve as expert systems for data generation, supplying the seed prompts and responses that smaller student models are then trained on \citep{chitale2026updeshsynthesizinggroundedinstruction,miranda2026polyglotteachersevaluatinglanguage}.

\begin{figure}[t]
    \centering
    \includegraphics[width=0.95\linewidth, trim={0 0.75cm 0 0}]{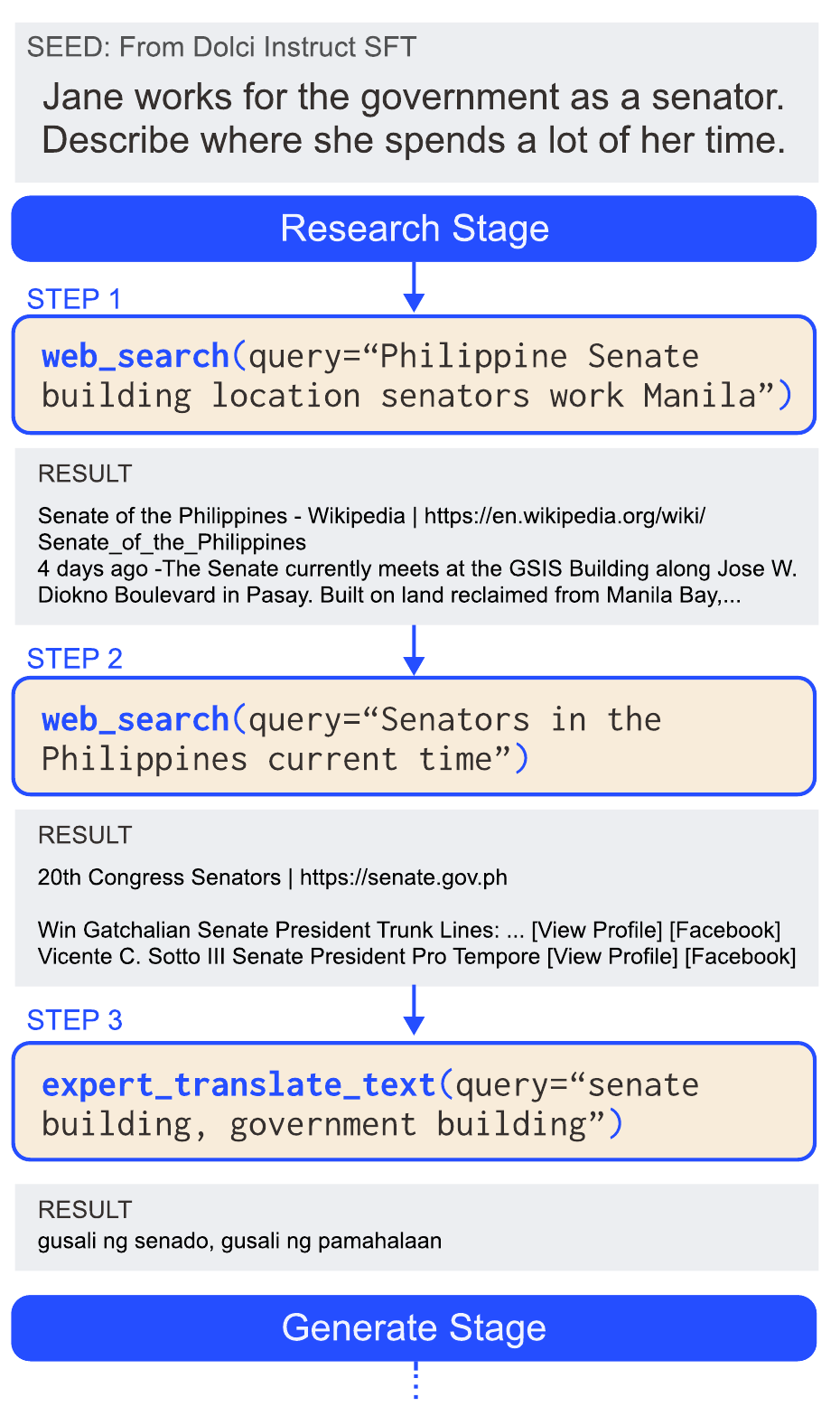}
    \caption{
      \textbf{An example of the Research Stage.}
      Given a seed prompt, \methodname{} thinks and plans, issues a sequence of tool-use calls (e.g., web search and translation), then proceeds to the Generate Stage where it synthesizes the SFT example in the target language.
    }
    \label{fig:research_stage}
\end{figure}

\section{The \methodname{} Framework}
\label{sec:smith}

\paragraph{Overview}
\update{\methodname{} synthesizes SFT data in two stages.
Given an English seed prompt and a target language, a teacher LM first researches the seed prompt using a set of external tools (\S\ref{sec:external_tools}), which it can call to query, retrieve, and verify information.
It then generates a multi-turn training example in the target language, conditioned on the seed prompt and what it found (\S\ref{sec:generation_pipeline}).}

\subsection{External Tools}
\label{sec:external_tools}

We group the set of available tools into three categories.
Detailed information, including API arguments, can be found in~\autoref{tab:datasmith_api} of the Appendix.

\paragraph{Web}
This set of tools provides the teacher LM with access to information from the Web.
For general web (\texttt{Web Search}) and news (\texttt{News Search}) queries, we use the DDGS library\footnote[1]{\url{https://pypi.org/project/ddgs/}}, which routes searches through proxy backends such as Brave and DuckDuckGo.
To fetch pages from Wikipedia (\texttt{Wikipedia}), we use the Wikipedia API, which defaults to the English edition because it offers broader coverage and is generally considered more reliable than smaller-language editions~\citep{roy-etal-2022-information,dignazi-etal-2026-language}.
Note that we also make the language-specific version of Wikipedia present in the context if it's available.

\paragraph{Linguistic Resources}
This set of tools enables the teacher LM to verify usage and improve its fluency when generating examples in languages other than English.
To obtain lexical definitions in the target language, we provide a dictionary tool (\texttt{Dictionary}) based on the Wiktionary API.
We also construct bilingual pairs (\texttt{Bilingual Lexicon}) mapping English to the target language using the PanLex dataset \citep{kamholz-etal-2014-panlex}.
Finally, we incorporate a collection of grammar books and instructional materials released under permissive licenses (\autoref{tab:grammar_books}), which we parse with PyMuPDF and retrieve over using BM25.

\paragraph{Expert Systems}
A function-calling teacher LM may lack the ability to handle multilingual data generation on its own.
To address this limitation, we expose a set of specialized expert systems, typically other models that the generator can query.
For language identification (\texttt{Language ID}), we use the GlotLID model \citep{kargaran-etal-2023-glotlid}, which offers broad coverage of low-resource languages.
For translation (\texttt{Translate}), we provide access to an expert model, TranslateGemma 27B \citep{finkelstein2026translategemmatechnicalreport}.
Finally, we allow the teacher to consult a separate LM (\texttt{Multilingual LM}), Qwen 3 32B \citep{yang2025qwen3technicalreport}, for additional support.

\subsection{Synthetic Data Pipeline}
\label{sec:generation_pipeline}

\paragraph{Seed Dataset}
\update{Each example starts from an English seed prompt sampled from a seed dataset.}
Because seed prompts are often tied to English-language or culturally specific contexts that do not transfer cleanly to other languages, the teacher LM treats them as inspiration for the example's topic rather than as strict templates.
\update{As a result, \methodname{} synthesizes multi-turn prompt-response pairs, instead of only responding to fixed seed prompts.}

\begin{table*}[t]
    \centering
    \setlength{\tabcolsep}{5pt}
    \renewcommand{\arraystretch}{0.9}
    \resizebox{\linewidth}{!}{%
        \begin{tabular}{@{}l |c| cccccc ccccc@{}}
            \toprule
                                                    &              & \multicolumn{6}{c}{\textbf{High}} & \multicolumn{5}{c}{\textbf{Low-Mid}}                                                                                                                                 \\
            \cmidrule(lr){3-8} \cmidrule(lr){9-13}
            \textbf{Method}                         & \textbf{Avg} & ara                               & ces                                  & deu           & fra         & jpn         & spa         & ceb         & ind         & swa         & tgl         & yor         \\
            \midrule
            Gemma 3 12B (no SFT)                       & 63.2         & 66.1                              & 57.7                                 & 67.9          & 63.6        & 71.2        & 71.9        & 45.6        & 70.9        & 71.3        & 55.4        & 53.6        \\
            \rowcolor{ourrowcolor}
            \quad + \methodname{} \textbf{(Ours)}   & \best{67.9}  & \best{68.3}                       & \best{66.0}                          & \best{70.2}   & 70.3        & \best{73.8} & \best{74.6} & \best{52.2} & \best{74.8} & \best{72.3} & \best{64.7} & \best{60.2} \\
            \quad + Teacher-only & 65.4         & 67.7                              & 64.1                                 & 68.3          & \textbf{70.8} & 72.7     & 71.8        & 48.9        & 72.5        & 68.2        & 57.7        & 56.8        \\
            \quad + Translate-Train                 & 55.5         & 53.2                              & 55.0                                 & 62.3          & 63.6        & 60.1        & 62.7        & 31.1        & 67.0        & 62.0        & 55.9        & 37.4        \\
            \bottomrule
        \end{tabular}%
    }
    \caption{
        \textbf{Main results across all languages.}
        Accuracy of \basemodel{} fine-tuned on data from each method, averaged across Global MMLU, Global PIQA, and CulturalBench and over three runs.
    }
    \label{tab:main_results_languages}
\end{table*}

\begin{table*}[t]
    \centering
    \setlength{\tabcolsep}{5pt}
    \renewcommand{\arraystretch}{0.9}
    \resizebox{\linewidth}{!}{%
        \begin{tabular}{@{}l cc|c| cc|c| cc|c|@{}}
            \toprule
                                                    & \multicolumn{3}{c}{\textbf{Global MMLU}} & \multicolumn{3}{c}{\textbf{Global PIQA}} & \multicolumn{3}{c}{\textbf{CulturalBench}}                                                                                       \\
            \cmidrule(lr){2-4} \cmidrule(lr){5-7} \cmidrule(lr){8-10}
            \textbf{Method}                         & High                                     & Low-Mid                                  & \textbf{Avg}                               & High        & Low-Mid     & \textbf{Avg} & High        & Low-Mid     & \textbf{Avg} \\
            \midrule
            Gemma 3 12B (no SFT)                       & 57.6                                     & 46.3                                     & 52.0                                       & 81.2        & 79.2        & 80.2         & 59.3        & 56.5        & 57.9         \\
            \rowcolor{ourrowcolor}
            \quad + \methodname{} \textbf{(Ours)}   & \best{64.6}                              & \best{55.9}                              & \best{60.2}                                & \best{82.5} & \best{82.8} & \best{82.6}  & \best{63.7} & \best{60.3} & \best{62.0}  \\
            \quad + Teacher-only & \textbf{63.8}                            & 52.1                                     & 57.9                                       & 80.3        & 77.5        & 78.9         & 62.8        & 57.0        & 59.9         \\
            \quad + Translate-Train                 & 58.4                                     & 51.6                                     & 55.0                                       & 72.5        & 69.2        & 70.9         & 46.4        & 38.2        & 42.3         \\
            \bottomrule
        \end{tabular}%
    }
    \caption{
        \textbf{Results for each benchmark, broken down by resource-level.}
        Downstream performance of \basemodel{} fine-tuned on data from each method, averaged over three runs per language.
        \textit{Avg} is the macro-average across resource-levels, computed over available benchmarks for each language.
        We show breakdowns for each language in \autoref{tab:per_language_combined}.
    }
    \label{tab:main_results_benchmarks}
\end{table*}

\paragraph{Data Generation}
Given this seed dataset, \methodname{}'s generation pipeline undergoes two stages:
\begin{enumerate}[leftmargin=3mm,topsep=0mm,itemsep=0mm]
   \item \textbf{Research Stage:}
   \update{the teacher LM iteratively calls tools and adds each result to its context.
   The stage ends when the teacher signals that it has gathered sufficient information, or when a time budget elapses (\autoref{fig:research_stage}).
   We refer to the resulting sequence of tool calls and results as the \textit{research trajectory}.}
   \item \textbf{Generate Stage:}
   guided by a system prompt (\autoref{fig:system_prompt}) and a generation prompt (\autoref{fig:generation_prompt}), \update{the teacher LM produces multi-turn prompt-response pairs in the target language, conditioned on the seed prompt and its research trajectory.}
   We apply a post-hoc filter to discard examples that depart from the ChatML format, as well as prompts not in the target language.
\end{enumerate}


\section{Experiments: Does \methodname{} Generate Better Supervision Data?}
\label{sec:experiments}

\subsection{Extrinsic: Student Model Performance}
\label{sec:student_model_performance}

In order to test whether \methodname{} is a better alternative for multilingual synthetic data generation,
we measure the \textit{performance} of a student model trained on this dataset on downstream tasks.

\paragraph{Target Languages}
We test on \numlanguages{} languages (\numhighresource{} high-resource and \numlowmidresource{} low- to mid-resource):
Arabic,
German,
French,
Spanish,
Japanese,
Czech,
Indonesian,
Tagalog,
Cebuano,
Swahili,
and
Yoruba.
See \autoref{tab:language_information} for more information.

\paragraph{Seed Data}
We draw seed prompts from open datasets curated for LM post-training, namely the Dolci dataset from OLMo 3 \citep{olmo2026olmo3} and the NVIDIA Nemotron datasets \citep{nvidia2025nvidianemotronnano2};~\autoref{tab:english_seed_prompts} lists all sources.

\paragraph{Pipeline Setup}
We use \fcmodel{} as our teacher LM.
We generate \numinstancesperlang{} training examples for each language.
This choice is based on works examining the effect of dataset size to elicit multilingual performance \citep{shaham-etal-2024-multilingual,shimabucoro2025posttrainersguidemultilingualtraining}.
\autoref{tab:dataset_statistics} shows additional information for the generated dataset.
For our main experiments, we perform SFT with LoRA, using \basemodel{} as the base model.
\autoref{tab:hyperparameters} shows the hyperparameters for finetuning, and \autoref{tab:models_used} lists all models used in our experiments.

\paragraph{Benchmarks}
We evaluate on the following downstream tasks:
factual knowledge \citep[Global MMLU,][]{singh-etal-2025-global},
physical reasoning \citep[Global PIQA,][]{chang2025globalpiqaevaluatingphysical},
and cultural knowledge \citep[CulturalBench,][]{chiu-etal-2025-culturalbench}.
We choose these benchmarks because they cover the majority of the languages in our experiment.
We report the average score per language across three runs.

\paragraph{Baselines}
We compare \methodname{} against two alternative ways of producing SFT data, training a separate student model on each:
\begin{itemize}[leftmargin=3mm,topsep=0mm,itemsep=0mm]
   \item \textit{Teacher-only:}
   the same teacher LM with reasoning enabled, but without tool access,
   prompted to generate \numinstancesperlang{} examples per language (see~\autoref{fig:generation_prompt_teacher_only} for the teacher-only prompt).
   \item \textit{Translate-Train:}
   we sample \numinstancesperlang{} English prompt-response examples from the same seed dataset and translate them into each target language using TranslateGemma 27B \citep{finkelstein2026translategemmatechnicalreport}, translating each turn independently while preserving the ChatML structure.
\end{itemize}

All baselines use the same base model (\basemodel{}) and training hyperparameters.
We additionally report the base model performance as a reference.
\autoref{sec:experimental_setup_and_hyperparameters} contains more information about our experimental and evaluation setup.

\paragraph{Results}
\methodname{} improves over the base model and outperforms all alternative synthetic data baselines, both across languages and across benchmarks.
It achieves the best score in 10 of 11 languages (\autoref{tab:main_results_languages}), trailing only on French ($-$0.5\,pp).
\textbf{The largest gains are in low- to mid-resource languages} ($+$5.5\,pp on average over the base model and $+$4.0\,pp over Teacher-only), such as Tagalog ($+$9.2\,pp), Yoruba ($+$6.6\,pp), Cebuano ($+$6.6\,pp), and Indonesian ($+$3.8\,pp).
\methodname{} also \textbf{ranks first on all three benchmarks} (\autoref{tab:main_results_benchmarks}), with the largest improvement on Global MMLU (46.3$\rightarrow$55.9, $+$9.5\,pp).
Interestingly, models trained on Translate-Train data frequently fail to follow the expected answer format at evaluation time, producing verbose or malformed responses (e.g., ``the right answer is A'' rather than the option letter). 
To give this baseline a fair comparison, we apply a best-effort parser to its outputs that extracts the intended answer; other methods do not exhibit this behavior and are scored as-is.
Furthermore, we also show that our findings generalize to other base model families such as 
Tiny Aya Global 3B \citep[\autoref{tab:per_language_combined_tinyaya},][]{salamanca2026tinyayabridgingscale} and 
Llama 3.1 \citep[\autoref{tab:per_language_combined_llama},][]{grattafiori2024llama3herdmodels}.
Overall, our findings suggest that grounding data generation in tool-use yields better supervision data than raw teacher knowledge or translation alone, 
with the clearest benefits for underserved languages.

Furthermore, we verify from controlled experiments that 
these gains stem from the usage of these tools as a whole rather than any single tool group (Appendix~\ref{sec:tool_group_ablation}),
are not artifacts of benchmark leakage through web search (Appendix~\ref{sec:contamination_analysis}),
persist even after controlling for the additional inference-time compute in \methodname{} (Appendix~\ref{sec:compute_matching}),
\update{and generalize even to a weaker teacher model (Appendix \ref{sec:weaker_teacher})}.

\subsection{Intrinsic: Human Evaluation}
\label{sec:human_evals}

\paragraph{Setup}
In order to assess the intrinsic quality of the generated data, 
we perform a human evaluation experiment on all target languages. 
We recruit 22 native or fluent speakers (2 for each language) from ProZ.
All evaluators are experts who have years of experience in translation and have previously completed AI evaluation tasks.
For each language, we sample \numannotations{} example pairs generated from the same seed prompt, one by \methodname{} and the other by the Teacher-Only baseline, and collect two annotations per pair.
We ask evaluators for their preference on a 5-point Likert scale (Strong A / Prefer A / Tie / Prefer B / Strong B).
The Tie option has two buttons, ``Tie (Both Good)'' and ``Tie (Both Bad)'', to distinguish the two judgments.
The evaluators state their preference across the following aspects:
naturalness, 
cultural appropriateness, 
instruction following, and
coherence.
Finally, we ask for their overall preference and provide a free-form text box where they explain why they prefer that option (Appendix~\ref{sec:intrinsic_human_evaluation}).

\begin{figure}[t]
    \centering
    \includegraphics[width=\linewidth, trim={0 0 0 0}]{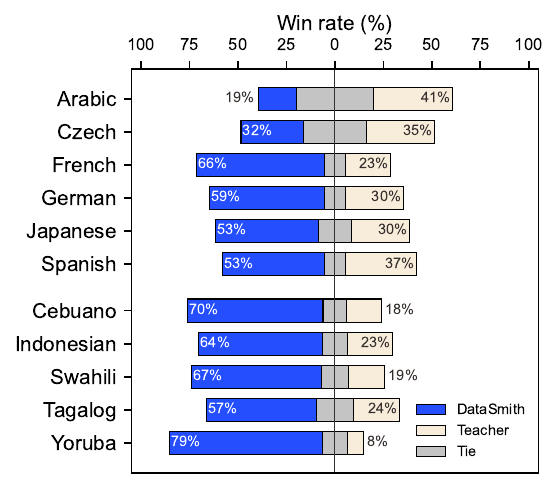}
    \caption{
        \textbf{Human evaluation win rates (overall preference).}
        Native and fluent speakers prefer \methodname{} in 9 of 11 languages, with the strongest margins in low- to mid-resource languages such as Yoruba (79\%) and Cebuano (70\%).
    }
    \label{fig:human_eval_winrates}
\end{figure}

\paragraph{Results}
\autoref{fig:human_eval_winrates} shows the overall preference win rates between \methodname{} and the Teacher-only baseline.
Native and fluent speakers prefer (avg. Cohen's $\kappa=0.64$) \methodname{} examples in 9 of 11 languages, with the largest margins in low- to mid-resource languages such as Yoruba (79\%) and Cebuano (70\%), consistent with the extrinsic student model gains reported in \S\ref{sec:student_model_performance}.
Analysis of aspect-based preferences reveals that \methodname{}-generated examples are more coherent and culturally relevant, while having strong instruction-following capabilities (\autoref{fig:human_eval_winrates_aspects}). 

However, \methodname{}-generated data for Arabic and Czech are less preferred by evaluators.
Freeform comments for Arabic cite wrong dialects and cultural missteps (e.g., mentioning pork), while Czech aspect ratings point to naturalness and coherence as the main drivers of teacher preference.
Interestingly, Japanese annotations are split: evaluators prefer \methodname{} overall, yet rate it lower on three aspects.
Freeform comments from evaluators reveal that while \methodname{}'s outputs stay closer to the seed prompt, they suffer from unnatural phrasing or an overly casual tone that clashes with cultural politeness norms.
\update{In an additional experiment described in Appendix~\ref{sec:factuality_audit}, native speakers of German, Tagalog, and Cebuano also judged \methodname{}-generated data as more factual than Teacher-only, with win rates of 62\% to 66\%.} 
Overall, these results confirm that tool-augmented generation via \methodname{} broadly improves data quality as perceived by native and fluent speakers, while the failure cases point to dialect and register mismatches as concrete targets for improvement.

\section{Analysis of Research Trajectories}
\label{sec:analysis}

\subsection{How does tool-use vary across languages and research steps?}
\label{sec:tool_use_patterns}

\paragraph{Setup}
In order to understand \methodname{}'s tool-use patterns, we track its \textit{research trajectory}, i.e., a sequence of tool-use calls it issues before writing each training example.
We assign every call to one of three families (\autoref{tab:datasmith_api}), and for each step we compute the share of examples that invoke each family or that have already stopped (\texttt{<|end\_research|>}), averaged across the languages in each language resource class.

\begin{figure}[t]
    \centering
    \includegraphics[width=0.95\linewidth, trim={0 0.5cm 0 0}]{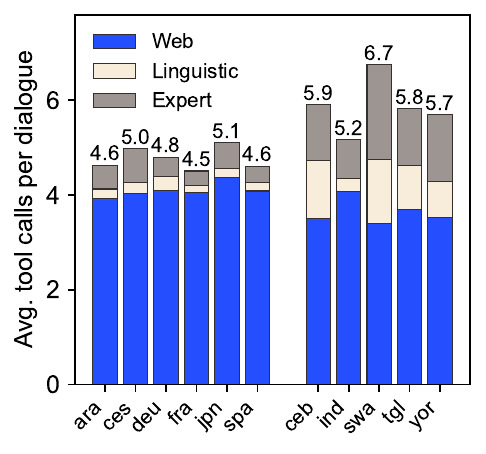}
    \caption{
      \textbf{Tool use by language.}
      Average number of tool-use calls per example, broken down by tool category,
      for high-resource (\textit{Left}) and low- to mid-resource (\textit{Right}) languages.
      Low- to mid-resource languages invoke more tools overall and rely more on linguistic resources, while web tools dominate across all languages.
    }
    \label{fig:tool_use_by_language}
\end{figure}

\begin{figure}[t]
    \centering
    \includegraphics[width=0.85\linewidth, trim={0.5cm 0.5cm 0.25cm 0}]{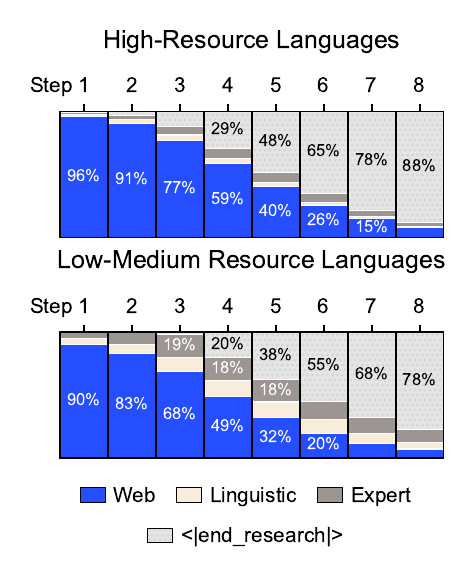}
    \caption{
      \textbf{Tool use across the research stage.}
      The teacher LM's action at each step of the research stage, with \texttt{<|end\_research|>} marking turns where it is satisfied and ends research.
      The teacher leans heavily on web search in early turns.
      When generating for low- to mid-resource languages, it researches for longer and relies more on linguistic and expert tools.
    }
    \label{fig:tool_use_turns}
\end{figure}

\paragraph{Results}
\autoref{fig:tool_use_by_language} shows the average number of tool-use calls per example for high- and low- to mid-resource languages.
We find that \methodname{} \textbf{invokes more tool-use calls for low- to mid-resource languages} (5.0--6.7 on average) than for high-resource ones (4.5--5.1), and that a larger fraction of these calls go to linguistic resources.
This suggests that low- to mid-resource languages require grounding in the language itself (e.g., vocabulary and usage), rather than in factual knowledge alone.
When looking at each step in~\autoref{fig:tool_use_turns}, Web dominates the first few turns across all languages, but there is \textbf{more diversity in the tool-use calls for low- to mid-resource languages in later steps.}
Together, these results show that \methodname{} adapts its research to the target language: for low- to mid-resource languages, it issues more tool-use calls and shifts them beyond web search toward linguistic and expert tools as research progresses.

\subsection{How good is \methodname{}'s research?}
\label{sec:research_trajectories}

\paragraph{Setup}
In order to measure the quality of \methodname{}'s research stage, 
we employ an LLM-as-a-judge\footnote{The rubrics were inspired by Search-R2 \citep{he2026searchr2enhancingsearchintegratedreasoning} on evaluating tool-use trajectories.} that scores each trajectory using the following rubrics (scored from 1--5):

\begin{itemize}[leftmargin=3mm,topsep=0mm,itemsep=0mm]
   \item \textit{Evidence groundedness:}
      whether the content of the synthesized example is supported by information the teacher actually retrieved through tools rather than asserted from its priors.
   \item \textit{Information density:}
      the proportion of the teacher's retrieved information that is relevant and useful for producing the sample.
   \item \textit{Research efficiency:}
      how efficiently the trajectory uses its tool-use calls.
      Also judges whether redundant tool-use calls were made by the teacher.
\end{itemize}

We sample 1k trajectories for each language and score them using \judgemodel{} \citep{openai2025gptoss120bgptoss20bmodel}.
When prompting the judge, we provide few-shot exemplars of reference research trajectories with human-annotated scores
in order to guide the model when scoring new trajectories (see \autoref{sec:llm_as_a_judge}).
We ran the experiment for three trials.

\paragraph{Measuring Judge Reliability}
In order to test whether an LLM judge is enough to determine the quality of the research trajectories, we compare the annotations of a human annotator and \judgemodel{}.
The overall inter-annotator agreement is 0.769 (Weighted Cohen's $\kappa$, full results in \autoref{tab:iaa_human_lm}).
We find high agreement across all rubrics, suggesting that \judgemodel{} applies our rubrics consistently with respect to human judgment.
Given this, we use the same judge model to score 1k trajectories per language.

\begin{figure}[t]
    \centering
    \includegraphics[width=0.90\linewidth, trim={0 0 0 0}]{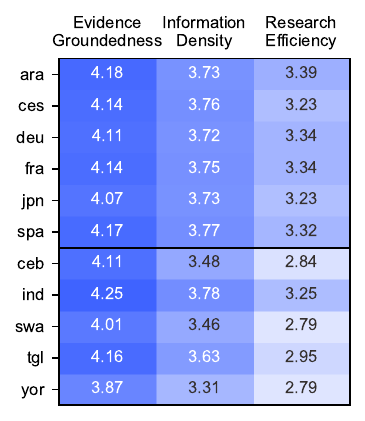}
    \caption{
      \textbf{Quality of \methodname{}'s research trajectories across languages (min: 1.0, max: 5.0).}
      We report the mean LLM-as-a-judge score (\judgemodel{}) over 1k trajectories per language along three axes.
    }
    \label{fig:traj_scores_heatmap}
\end{figure}

\paragraph{Results}
\autoref{fig:traj_scores_heatmap} shows the average score per criterion over 1k trajectories for each language.
In general, we find that the \textbf{research trajectories are well-grounded in evidence} across most languages.
This suggests that most of the SFT examples synthesized during the Generate stage rely on information actually gathered during research rather than the teacher's priors.
However, \textbf{research efficiency is the weakest of the three rubrics}, and this drop is more pronounced for low-resource languages such as Yoruba and Swahili (below the divider).
An inefficient research stage tends to issue redundant tool-use calls, often with similar parameters.
We show an example for Yoruba in \autoref{fig:yoruba_inefficient_calls}.
Overall, we find the quality of \methodname{}'s research trajectories to be satisfactory,
as the mean of the three rubrics for each language is better than average (between 3.35 and 3.79).

\section{Related Work}

Synthetic data generation has become a compelling alternative to native human annotation for obtaining multilingual data due to its scalability and cost \citep{long-etal-2024-llms,miranda2026polyglotteachersevaluatinglanguage}.
Prior works make use of external sources to augment multilingual synthetic data generation such as
machine translation systems \citep{li2023bactrianxmultilingualreplicableinstructionfollowing,lai-etal-2023-okapi},
Wikipedia \citep{chung2025translationllmbaseddatageneration,chitale2026updeshsynthesizinggroundedinstruction},
or native web corpora \citep{koksal-etal-2025-muri}, among many others.
However, these are often done via specialized and handcrafted pipelines set beforehand by the pipeline designer.
This becomes challenging when information from these external sources is lacking, as is often the case for low-resource languages \citep{roy-etal-2022-information,kreutzer-etal-2022-quality}.
\methodname{} addresses these limitations in two ways.
\update{First, the teacher LM has access to a broad set of sources, so it can draw on others when one is lacking.}
Second, new sources can be added as tools without redesigning the pipeline, since \methodname{} relies only on the teacher's reasoning and tool-calling capabilities.


\section{Conclusion and Discussion}

In this work, we introduced \methodname{}, a multilingual data generation framework that grounds a teacher LM in external knowledge through tool-use.
Our results suggest a path to better multilingual supervision data, i.e., by equipping teachers with access to the right external sources.

\paragraph{Tools are beneficial when the teacher's knowledge is limited.}
\update{Across our experiments, \methodname{} yields larger improvements in settings where the teacher has less knowledge of the target language.
The gains are larger for low- to mid-resource languages, and we observe similar gains even with a weaker teacher LM.
Removing linguistic resources also hurts less-resourced languages more, from 0.11 points for German to 2.45 points for Tagalog (Appendix~\ref{sec:tool_group_ablation}).
This suggests that tools are especially useful for languages where synthetic data generation is difficult.}

\paragraph{Linguistic resources are still important.}
\update{Our results also show that resources long used in multilingual dataset creation remain useful in the era of synthetic data.
For less-resourced languages, the teacher relies more on grammar books and bilingual lexicons (\S\ref{sec:tool_use_patterns}), and removing them hurts downstream performance (Appendix~\ref{sec:tool_group_ablation}).
We therefore see continued efforts to digitize and openly license such resources as complementary to synthetic data generation rather than replaced by it.}

\medskip

By treating multilingual data generation as tool-augmented research, \methodname{} opens up a broader design space, most of which we leave to future work.
In particular, we find potential in automated tool-choice design or training specialized data generator LMs as seen in contemporary research on agentic data systems \citep{kulikov2026autodata,singh2026inventdatasetmeasuringdataset}.
Finally, we hope that \methodname{} points future work towards more inclusive language technologies, bridging long-standing practices in dataset creation (not replacing them) with the emerging tool-use capabilities of modern language models.




\section*{Limitations}
Our work comes with limitations.
First, the quality of the data generated by \methodname{} is dependent on the design of its harness and the choice of external tools.
We mitigate this by grounding our tool choice in sources commonly used for constructing multilingual datasets (\S\ref{sec:background}), but alternative tool combinations may yield different results, which we leave for future work.
Second, our framework assumes that these tools adequately cover the target language.
This assumption weakens as we move down the resource hierarchy because Wikipedia coverage varies widely in both size and quality across languages, and many languages lack digitized grammar books or lexicons.
In addition, expert translation and language identification models only support a subset of the world's languages.
\update{Third, our Translate-Train baseline underperforms the base model in most languages, partly because the resulting models often fail to follow the expected answer format (\S\ref{sec:student_model_performance}).
A stronger translation model or post-hoc format filtering may yield a more competitive baseline.}
Finally, \update{the quality of \methodname{}'s data depends on the capability of the teacher LM.
Our main experiments use \fcmodel{}, which has strong function-calling capabilities over long horizons.
With a weaker teacher (Qwen 3.8 27B), \methodname{} still outperforms the baselines, but its gains are smaller (Appendix~\ref{sec:weaker_teacher}).
}

\section*{Ethics Statement}
Synthetic data generation carries the risk of perpetuating biases present in the models involved in the pipeline.
Although \methodname{} grounds generation in external sources, the teacher LM, the expert systems it consults, and even sources such as web search results and Wikipedia can encode societal and cultural biases, which may propagate into the generated examples and, ultimately, into the student models trained on them.
We partially mitigate this through grounding and human evaluation.
\makeatletter
\ifacl@finalcopy
    For the human evaluation experiments, we provided compensation as prescribed by the National Living Wage in the United Kingdom and as agreed upon with individual evaluators.

    The project has received ethical approval from the Research Ethics Committee of the Faculty of Modern and Medieval Languages \& Linguistics at the University of Cambridge.
\else
    For the human evaluation itself, we compensated evaluators above the prescribed living wage of the region and the study has been approved by an Ethics Review Board.
\fi
\makeatother

\makeatletter
\ifacl@finalcopy
    \section*{Acknowledgments}

    We are grateful to the evaluators who participated in our human evaluation study for their careful and thoughtful judgments, and to Songbo Hu of LTL for aiding with the data collection setup for ProZ.
    LJVM and AK acknowledge the support of the UKRI Frontier Grant EP/Y031350/1 (EQUATE).
    Compute was provided by the Isambard AI National AI Research Resource (AIRR) ST/AIRR/I-A-I/1023 and the Microsoft Research Azure AI Grant.
    LJVM also thanks the team at Microsoft Research Nairobi and members of the Language Technology Lab for discussions on this work.
\fi
\makeatother

\bibliography{custom}

\clearpage
\appendix

\onecolumn
\addtocontents{toc}{\protect\setcounter{tocdepth}{2}}
\section*{Appendix}
\renewcommand{\contentsname}{}
\tableofcontents
\twocolumn

\section{Information About Use of AI Assistants}
We used LLMs when preparing the manuscript and writing research code. 
Specifically, we used Opus 4.6 to improve grammar, usage, and to brainstorm research titles.
For research code, we use Opus 4.6 and Codex to optimize the wording of prompts (see~\autoref{fig:system_prompt},~\autoref{fig:generation_prompt}, and~\autoref{fig:generation_prompt_teacher_only}) and to debug errors.
All scientific claims and interpretations are solely our own. 
We reviewed and revised all LLM-assisted text.

\section{Computational Budget}
All experiments were performed in a cluster containing NVIDIA GH200/H100 chips.
On the same chip, data generation via \methodname{} can take 1-1.5 hours to produce roughly 5k instances.
Supervised finetuning takes around an hour for a 12B model using LoRA and 5k instances.
Evaluation takes 30 minutes for all three trials.

\section{Experimental Setup and Hyperparameters}
\label{sec:experimental_setup_and_hyperparameters}

\paragraph{Finetuning}
We use the Unsloth framework \citep{unsloth} for supervised finetuning.
For LoRA, we set $r=16$ and $\alpha=16$. 
We also implement early-stopping based on a held-out validation set (5\% of training data).

\begin{table}[H]
    \centering
    \resizebox{\columnwidth}{!}{%
        \begin{tabular}{lrlr}
            \toprule
            \textbf{Hyperparameter} & \textbf{Value} & \textbf{Hyperparameter} & \textbf{Value} \\
            \midrule
            Learning rate           & 2e-4           & Batch size              & 32             \\
            Epochs                  & 2              & Grad. Acum. Steps       & 4              \\
            Max seq. length         & 2,048         & Weight decay            & 0.001          \\
            Optimizer               & AdamW          & Scheduler               & Linear         \\
            \bottomrule
        \end{tabular}%
    }
    \caption{Hyperparameters for finetuning a 12B student model from \basemodel{} with LoRA.}
    \label{tab:hyperparameters}
\end{table}

\paragraph{Evaluation}
For evaluation, we use \texttt{lm-eval-harness} \citep{evalharness,biderman2026lessonstrenchesreproducibleevaluation} for the canonical evaluation setup of Global MMLU and Global PIQA.
We then implement CulturalBench's easy and hard subsets as custom tasks.
When reporting CulturalBench results, we report the average of both subsets in order to have a single number.
Finally, since CulturalBench's subsets are divided per language, we map each language to the country where it is widely spoken (\autoref{tab:culturalbench_country_map}).

\begin{table}[t]
\centering
\begin{tabular}{@{}l l l@{}}
\toprule
\textbf{Language} & \textbf{Code} & \textbf{Country Subset} \\
\midrule
Arabic     & ara & --  \\
Cebuano    & ceb & Philippines \\
Czech      & ces & Czech Republic \\
French     & fra & France \\
German     & deu & Germany \\
Indonesian & ind & Indonesia \\
Japanese   & jpn & Japan \\
Spanish    & spa & Spain \\
Swahili    & swa & --  \\
Tagalog    & tgl & Philippines \\
Yoruba     & yor & Nigeria \\
\bottomrule
\end{tabular}
\caption{
   \textbf{Mapping from evaluation language to CulturalBench country subset.} 
   Since Arabic and Swahili are macrolanguages spoken in different countries with widely different cultures,
   we decide to not evaluate them on CulturalBench.
   On the other hand, Tagalog and Cebuano share the Philippines subset.
}
\label{tab:culturalbench_country_map}
\end{table}

\section{Full Experimental Results}

In order to report robust results for~\autoref{tab:main_results_languages} and~\autoref{tab:main_results_benchmarks}, 
we finetune \basemodel{} thrice and perform evaluation once.
We report the average across these trials in~\autoref{tab:per_language_combined}.
We also report full results for all three student base models in \autoref{tab:per_language_combined}, \autoref{tab:per_language_combined_tinyaya}, and \autoref{tab:per_language_combined_llama}.

\clearpage
\begin{table*}[t]
    \centering
    \renewcommand{\arraystretch}{0.84}
    \setlength{\tabcolsep}{4pt}
    \begin{tabularx}{\linewidth}{@{}l l X@{}}
        \toprule
        \textbf{Category} & \textbf{Tool}   & \textbf{Representative Works}                                                                                   \\
        \midrule
        \multirow{3}{*}{Web}
                          & Search          & \citet{artetxe-etal-2022-corpus,li-etal-2023-transfer}                                                 \\
                          & Wikipedia       & \citet{pan-etal-2017-cross,schwenk-etal-2021-wikimatrix,zhang-etal-2023-miracl}                        \\
                          & News            & \citet{hasan-etal-2021-xl,hwang2024newsqsmultisourcequestiongeneration,bozkurt-2024-thesis}            \\
        \midrule
        \multirow{3}{*}{Linguistic}
                          & Dictionary      & \citet{zhang-etal-2024-hire,ghazvininejad2023dictionarybasedphraselevelpromptinglarge}                 \\
                          & Lexicon         & \citet{wang-etal-2022-expanding,jones-etal-2023-gatitos,yong-etal-2024-lexc}                            \\
                          & Grammar Book    & \citet{hus-anastasopoulos-2024-back,tanzer2024a}                                                       \\
        \midrule
        \multirow{3}{*}{Expert Systems}
                          & Translator      & \citet{artetxe-etal-2023-revisiting,muennighoff-etal-2023-crosslingual,lai-etal-2023-okapi}            \\
                          & Language ID     & \citet{caswell-etal-2020-language,burchell-etal-2023-open,kargaran-etal-2023-glotlid}                  \\
                          & Multilingual LM & \citet{chitale2026updeshsynthesizinggroundedinstruction,miranda2026polyglotteachersevaluatinglanguage} \\
        \bottomrule
    \end{tabularx}
    \caption{
        \textbf{External tools used in multilingual dataset construction.}
        Based on the taxonomy from prior works \citep{yu-etal-2022-beyond,wang-etal-2025-bring,pava2026how}, we organize the tools across three categories and show representative works that constructed datasets by harnessing each tool.
    }
    \label{tab:background_tools}
\end{table*}

\begin{table*}[t]
    \centering
    \begin{tabular}{@{}lll@{}}
        \toprule
        \textbf{Language} & \textbf{Grammar Book}                             & \textbf{License} \\
        \midrule
        Cebuano           & \citet{baura1967cebuano}                          & Public domain    \\
        Czech             & \citet{nigrin1918bohemian}                        & Public domain    \\
                          & \citet{hilchey2018realityczech}                   & CC-BY-SA 3.0     \\
        Indonesian        & \citet{fsi1970indonesian}                         & Public domain    \\
                          & \citet{agustini2023advanced}                      & CC-BY-NC 4.0     \\
        Swahili           & \citet{thompson2001swahili}                       & Public domain    \\
                          & \citet{mwangi2020elementary}                      & CC-BY-SA 4.0     \\
        Tagalog           & \citet{bloomfield1917tagalog}                     & Public domain    \\
                          & \citet{dli1985headstart,dli1985headstartcultural} & Public domain    \\
        Yoruba            & \citet{crowther1843vocabulary,crowther1852yoruba} & Public domain    \\
                          & \citet{stevick1963yoruba}                         & Public domain    \\
        \bottomrule
    \end{tabular}%
    \caption{
        \textbf{Grammar books used for \methodname{}.}
        For languages at resource level 4 or below \citep{joshi-etal-2020-state}, we provide a tool that searches a grammar book.
        We list the grammar book used for each language along with its license.
        Most grammar books fall under public domain, while some have permissible licenses.
    }
    \label{tab:grammar_books}
\end{table*}

\clearpage
\begin{table*}[t]
    \centering
    \small
    \setlength{\tabcolsep}{6pt}
    \renewcommand{\arraystretch}{1.05}
    \begin{tabularx}{\textwidth}{@{}>{\ttfamily\raggedright\arraybackslash}p{0.34\textwidth}X@{}}
        \toprule
        \normalfont\textbf{Function}                                        & \textbf{Description}                                                                                                                                                                                                                                                                                                                       \\
        \midrule
        \multicolumn{2}{@{}l}{\normalfont\textbf{Web}}                                                                                                                                                                                                                                                                                                                                                                   \\
        \midrule
        web\_search(query, max\_results=5)                                  & General web search. Returns titles, URLs, and short snippets. Use for finding sources and quick factual lookups where a snippet is enough.                                                                                                                                                                                                 \\
        \addlinespace
        web\_news\_search(query, max\_results=5)                            & Recent news articles. Returns date, source, title, URL, and snippet. Prefer over \texttt{web\_search} for time-sensitive information.                                                                                                                                                                                                      \\
        \addlinespace
        web\_read\_url(url, max\_chars=8192)                                & Fetch the full readable body of a page (markdown). Use only when you need the actual article text. Do not call it if a \texttt{web\_search} snippet already answers the question.                                                                                                                                                          \\
        \addlinespace
        wikipedia\_search(query, max\_results=5)                            & Search Wikipedia for articles matching a query. Returns titles and short snippets. The agent is instructed to phrase the \texttt{query} in English even when the example is being generated in another language.                                                                                                              \\
        \addlinespace
        wikipedia\_fetch\_page(title, max\_chars=8192)                      & Fetch the full plain-text content of a Wikipedia article. Used after \texttt{wikipedia\_search} to get the actual article body for grounding; pass the exact title returned by search.                                                                                                                                                     \\
        \midrule
        \multicolumn{2}{@{}l}{\normalfont\textbf{Linguistic Resources}}                                                                                                                                                                                                                                                                                                                                                  \\
        \midrule
        linguistic\_wiktionary\_lookup(word, lang="English")                & Look up a word on Wiktionary for definitions, part of speech, example sentences, and morphology. Searches English Wiktionary (\texttt{en.wiktionary.org}), which has entries for all languages. Set \texttt{lang} to the full language name as it appears on Wiktionary (e.g., \texttt{"Tagalog"}, \texttt{"Swahili"}, \texttt{"German"}). \\
        \addlinespace
        linguistic\_translate\_word(word, source\_lang="eng", target\_lang) & Translate a word using a pre-built bilingual dictionary from PanLex. Uses ISO 639-3 language codes (e.g., \texttt{"eng"}, \texttt{"tgl"}, \texttt{"swh"}). If the dictionary hasn't been built yet, it will be built automatically in the background on first call.                                                                        \\
        \addlinespace
        linguistic\_search\_grammar(query, lang="tgl", max\_results=3)      & Search a pre-indexed grammar reference book for information about the target language. Returns matching passages with page numbers. Use for morphology, syntax, verb conjugation, sentence patterns, etc. Uses BM25 (via \texttt{bm25s}) over chunks extracted from a PDF.                                                                 \\
        \addlinespace
        linguistic\_read\_grammar\_page(lang="tgl", page)                   & Read a specific page from a grammar index. Use after \texttt{linguistic\_search\_grammar} to read surrounding context for a relevant passage.                                                                                                                                                                                              \\
        \midrule
        \multicolumn{2}{@{}l}{\normalfont\textbf{Expert Systems}}                                                                                                                                                                                                                                                                                                                                                        \\
        \midrule
        expert\_translate\_text(text, source\_lang="en", target\_lang)      & Translate a passage of text using a dedicated translation model. Uses the TranslateGemma prompt format (\texttt{<<<source>>>en<<<target>>>tl<<<text>>>...}). \texttt{source\_lang} and \texttt{target\_lang} must be ISO 639-1 Alpha-2 language codes (e.g., \texttt{"tl"}, \texttt{"sw"}).                                                \\
        \addlinespace
        expert\_language\_id(text, top\_k=1)                                & Identify the language of a text passage using GlotLID. Returns an ISO 639-3 code with script (e.g., \texttt{tgl\_Latn}, \texttt{ceb\_Latn}) and confidence score. Use to verify generated text is in the target language.                                                                                                                  \\
        \addlinespace
        expert\_consult\_multilingual\_lm(query, lang="English")            & Ask a strong multilingual LM for help. Use for verifying phrasing, checking grammar, suggesting idioms, or getting a second opinion on generated text.                                                                                                                                                                                     \\
        \bottomrule
    \end{tabularx}
    \caption{
        \textbf{\methodname{} API.}
        Functions and their keyword arguments exposed to the agent.
    }
    \label{tab:datasmith_api}
\end{table*}

\clearpage
\begin{table*}[t]
    \centering
    \resizebox{\linewidth}{!}{%
        \begin{tabular}{@{}lllcccc@{}}
            \toprule
                              &                    &                                &              & \multicolumn{3}{c}{\textbf{Evaluation Benchmarks}}                               \\
            \cmidrule(lr){5-7}
            \textbf{Language} & \textbf{ISO 639-3} & \makecell[l]{\textbf{Resource}                                                                                                   \\ \textbf{Availability}} & \makecell[c]{\textbf{Translation} \\ \textbf{Support}} & \makecell[c]{\textbf{Global PIQA}\\\citep{chang2025globalpiqaevaluatingphysical}} & \makecell[c]{\textbf{Global MMLU}\\\citep{singh-etal-2025-global}} & \makecell[c]{\textbf{CulturalBench}\\\citep{chiu-etal-2025-culturalbench}} \\
            \midrule
            Arabic            & ara                & 5 (High)                       & $\checkmark$ & $\checkmark$                                       & $\checkmark$ & ---          \\
            German            & deu                & 5 (High)                       & $\checkmark$ & $\checkmark$                                       & $\checkmark$ & $\checkmark$ \\
            French            & fra                & 5 (High)                       & $\checkmark$ & $\checkmark$                                       & $\checkmark$ & $\checkmark$ \\
            Spanish           & spa                & 5 (High)                       & $\checkmark$ & $\checkmark$                                       & $\checkmark$ & $\checkmark$ \\
            Japanese          & jpn                & 5 (High)                       & $\checkmark$ & $\checkmark$                                       & $\checkmark$ & $\checkmark$ \\
            Czech             & ces                & 4 (Medium-High)                & $\checkmark$ & $\checkmark$                                       & $\checkmark$ & $\checkmark$ \\
            Indonesian        & ind                & 3 (Medium)                     & $\checkmark$ & $\checkmark$                                       & $\checkmark$ & $\checkmark$ \\
            Tagalog           & tgl                & 3 (Medium)                     & $\checkmark$ & $\checkmark$                                       & $\checkmark$ & $\checkmark$ \\
            Cebuano           & ceb                & 3 (Medium)                     & $\checkmark$ & ---                                                & ---          & $\checkmark$ \\
            Swahili           & swa                & 2 (Low-Medium)                 & $\checkmark$ & $\checkmark$                                       & $\checkmark$ & ---          \\
            Yoruba            & yor                & 2 (Low-Medium)                 & $\checkmark$ & $\checkmark$                                       & $\checkmark$ & $\checkmark$ \\
            \bottomrule
        \end{tabular}%
    }
    \caption{
        \textbf{Language information.}
        We use \methodname{} to generate synthetic data for the \numlanguages{} languages listed above, with resource classifications drawn from \citet{joshi-etal-2020-state}.
        We indicate whether each language is supported by a translation model \citep[TranslateGemma,][]{finkelstein2026translategemmatechnicalreport}.
        We also mark whether a language appears as an evaluation subset in our downstream benchmarks.
        Resource availability is based on \citet{joshi-etal-2020-state} classification.
    }
    \label{tab:language_information}
\end{table*}

\begin{table*}[t]
    \centering
    \setlength{\tabcolsep}{6pt}
    \resizebox{\textwidth}{!}{%
        \begin{tabular}{@{}lrr@{}}
            \toprule
            \textbf{Source}                                                           & \textbf{\# Prompts}    & \textbf{License}      \\
            \midrule
            Nemotron Instruction Following Chat \citep{nvidia2025nvidianemotronnano2} & 426{,}009              & CC-BY 4.0, ODC-BY 1.0 \\
            Wildchat \citep{zhao2024wildchat}                                         & 285{,}139              & ODC-BY 1.0            \\
            Dolci Instruct OpenThoughts3+ Science \citep{olmo2026olmo3}               & 96{,}006               & ODC-BY 1.0            \\
            FLAN \citep{wei2022finetuned}                                             & 84{,}968               & Apache 2.0            \\
            OpenMathInstruct 2 \citep{toshniwal2025openmathinstruct}                  & 50{,}000               & CC-BY-4.0             \\
            Tulu 3 Persona MATH \citep{lambert2025tulu}                               & 30{,}000               & ODC-BY 1.0            \\
            Dolci Logic Puzzles \citep{olmo2026olmo3}                                 & 20{,}000               & ODC-BY 1.0            \\
            Tulu 3 Persona GSM \citep{lambert2025tulu}                                & 20{,}000               & ODC-BY 1.0            \\
            Tulu 3 Persona Algebra \citep{lambert2025tulu}                            & 19{,}994               & ODC-BY 1.0            \\
            TableGPT \citep{li-etal-2024-table}                                       & 4{,}580                & MIT                   \\
            SciRiff  \citep{wadden-etal-2025-sciriff}                                 & 4{,}273                & ODC-BY 1.0            \\
            Aya \citep{singh-etal-2024-aya}                                           & 2{,}504                & Apache 2.0            \\
            OpenAssistant \citep{kopf2023openassistant}                               & 2{,}223                & Apache 2.0            \\
            \midrule
            \textbf{Total}                                                            & \textbf{1{,}045{,}696}                         \\
            \bottomrule
        \end{tabular}%
    }
    \caption{
        \textbf{Sources of English seed prompts used in \methodname{}.}
        Breakdown of the English instruction-tuning datasets from which seed prompts are drawn, along with the number of prompts sampled from each source.
    }
    \label{tab:english_seed_prompts}
\end{table*}

\clearpage
\begin{table*}[t]
    \centering
        \begin{tabular}{@{}lccccc@{}}
            \toprule
                              &                                                        &                    &                    & \multicolumn{2}{c}{\textbf{Avg. Tokens}}    \\
            \cmidrule(lr){5-6}
            \textbf{Language} & \makecell[c]{\textbf{Avg.}                                                                                                                \\ \textbf{Rounds}} & \textbf{Distinct-1} & \textbf{Distinct-2} & \textbf{User} & \textbf{Assistant} \\
            \midrule
            Arabic            & 2.51                                                   & 0.603              & 0.237              & 46.2          & 161.4              \\
            Cebuano           & 2.44                                                   & 0.499              & 0.171              & 55.0          & 162.3              \\
            Czech             & 2.47                                                   & 0.615              & 0.227              & 61.3          & 191.2              \\
            French            & 2.49                                                   & 0.568              & 0.255              & 50.3          & 167.2              \\
            German            & 2.44                                                   & 0.629              & 0.312              & 49.5          & 166.5              \\
            Indonesian        & 2.46                                                   & 0.583              & 0.299              & 45.6          & 149.0              \\
            Japanese          & 2.46                                                   & 0.582              & 0.288              & 41.4          & 146.2              \\
            Spanish           & 2.49                                                   & 0.573              & 0.284              & 47.3          & 157.7              \\
            Swahili           & 2.47                                                   & 0.556              & 0.141              & 55.7          & 157.0              \\
            Tagalog           & 2.47                                                   & 0.524              & 0.164              & 53.2          & 166.9              \\
            Yoruba            & 2.51                                                   & 0.387              & 0.145              & 100.1         & 257.0              \\
            \bottomrule
        \end{tabular}%
    \caption{
        \textbf{Statistics of \methodname{}-generated datasets per language.}
        We report the average number of rounds per example, where each round consists of one user and one assistant turn, lexical diversity based on \citet{li-etal-2016-diversity} (Distinct-1 and Distinct-2), and the average token counts per turn using the Gemma 3 tokenizer.
    }
    \label{tab:dataset_statistics}
\end{table*}

\begin{table*}[t]
    \centering
    \small
    \setlength{\tabcolsep}{4pt}
    \begin{tabularx}{\linewidth}{@{}
        >{\raggedright\arraybackslash}p{0.40\linewidth}
        >{\raggedright\arraybackslash}p{0.10\linewidth}
        >{\raggedright\arraybackslash}p{0.15\linewidth}
        X@{}}
        \toprule
        \textbf{Model}                                                          & \textbf{Provider} & \textbf{License}            & \textbf{Usage}                                                              \\
        \midrule
        \fcmodel{} \citep{kimiteam2025kimik2}                                   & Moonshot AI       & Modified MIT                & Teacher LM that runs the research and generate stages              \\
        \basemodel{} \citep{gemmateam2025gemma3technicalreport}                 & Google DeepMind   & Gemma Terms of Use          & Base student model for our main experiments                      \\
        Tiny Aya Global 3B \citep{salamanca2026tinyayabridgingscale}            & Cohere Labs       & CC-BY-NC 4.0                & Additional student model                                                    \\
        Llama 3.1 8B Instruct \citep{grattafiori2024llama3herdmodels}           & Meta              & Llama 3.1 Community License & Additional student model                                                    \\
        TranslateGemma 27B \citep{finkelstein2026translategemmatechnicalreport} & Google DeepMind   & Gemma Terms of Use          & \texttt{Translate} tool                                                     \\
        Qwen 3 32B \citep{yang2025qwen3technicalreport}                         & Alibaba Qwen      & Apache 2.0                  & \texttt{Multilingual LM} tool                                               \\
        \judgemodel{} \citep{openai2025gptoss120bgptoss20bmodel}                & OpenAI            & Apache 2.0                  & LLM-as-a-judge for scoring research trajectories                            \\
        \bottomrule
    \end{tabularx}
    \caption{
        \textbf{Models used in this work.} We list every model involved in generation, training, and evaluation, together with its license and its role in our pipeline.
    }
    \label{tab:models_used}
\end{table*}

\clearpage
\begin{table*}[t]
    \centering
    \setlength{\tabcolsep}{5pt}

    \begin{tabular}{@{}l ccccc@{}}
        \multicolumn{6}{@{}l}{\textit{Low- to Mid-Resource Languages}}                                                                                                                                                \\
        \toprule
        \textbf{Method}& \textbf{Cebuano}         & \textbf{Indonesian}        & \textbf{Swahili}         & \textbf{Tagalog}         & \textbf{Yoruba}          \\
        \midrule
        \multicolumn{6}{@{}l}{\textit{Global MMLU} \citep{singh-etal-2025-global}}                                                                                                                                    \\
        \midrule
        Gemma 3 12B (no SFT)                       & ---                      & 58.2          & 60.6        & 39.7        & 26.7        \\
        \rowcolor{ourrowcolor}
        \quad + \methodname{} \textbf{(Ours)}   & ---                      & \best{67.7}   & \best{61.7} & \best{56.0} & \best{38.0} \\
        \quad + Teacher-only & ---                      & 65.8          & 54.0        & 52.3        & 36.3        \\
        \quad + Translate-Train                 & ---                      & 64.5          & 59.7        & 52.8        & 29.3        \\
        \midrule
        \multicolumn{6}{@{}l}{\textit{Global PIQA} \citep{chang2025globalpiqaevaluatingphysical}}                                                                                                                     \\
        \midrule
        Gemma 3 12B (no SFT)                       & ---                      & 95.0          & 82.0        & 81.0        & 59.0        \\
        \rowcolor{ourrowcolor}
        \quad + \methodname{} \textbf{(Ours)}   & ---                      & \best{97.0}   & \best{83.0} & \best{88.0} & \best{63.0} \\
        \quad + Teacher-only & ---                      & 94.0          & 82.3        & 75.3        & 58.3        \\
        \quad + Translate-Train                 & ---                      & 90.3          & 64.3        & 78.0        & 44.3        \\
        \midrule
        \multicolumn{6}{@{}l}{\textit{CulturalBench} \citep{chiu-etal-2025-culturalbench}}                                                                                                                            \\
        \midrule
        Gemma 3 12B (no SFT)                       & 45.6        & \textbf{59.6} & ---                      & 45.6        & 75.0        \\
        \rowcolor{ourrowcolor}
        \quad + \methodname{} \textbf{(Ours)}   & \best{52.2} & \best{59.6}   & ---                      & \best{50.0} & \best{79.5} \\
        \quad + Teacher-only & 48.9        & 57.7          & ---                      & 45.6        & 75.8        \\
        \quad + Translate-Train                 & 31.1        & 46.2          & ---                      & 37.0        & 38.6        \\
        \bottomrule
    \end{tabular}

    \vspace{1em}

    \begin{tabular}{@{}l cccccc@{}}
        \multicolumn{7}{@{}l}{\textit{High-Resource Languages}}                                                                                                                                \\
        \toprule
        \textbf{Method}                         & \textbf{Arabic}            & \textbf{Czech}             & \textbf{French}            & \textbf{German}            & \textbf{Japanese}          & \textbf{Spanish}         \\
        \midrule
        \multicolumn{7}{@{}l}{\textit{Global MMLU} \citep{singh-etal-2025-global}}                                                                                                             \\
        \midrule
        Gemma 3 12B (no SFT)                       & 55.2          & 42.2          & 51.7          & 67.1         & 62.4        & 67.1        \\
        \rowcolor{ourrowcolor}
        \quad + \methodname{} \textbf{(Ours)}   & \best{60.3}   & 61.1          & 65.2          & 66.2          & \best{64.3} & \best{70.5} \\
        \quad + Teacher-only & 58.6          & 56.1          & \textbf{68.0} & \textbf{67.8} & 63.6        & 68.5        \\
        \quad + Translate-Train                 & 52.4          & \textbf{62.2} & 62.4          & 58.1          & 54.3        & 61.3        \\
        \midrule
        \multicolumn{7}{@{}l}{\textit{Global PIQA} \citep{chang2025globalpiqaevaluatingphysical}}                                                                                              \\
        \midrule
        Gemma 3 12B (no SFT)                       & \textbf{77.0} & 79.0          & 82.0          & 82.0          & 86.0        & 81.0        \\
        \rowcolor{ourrowcolor}
        \quad + \methodname{} \textbf{(Ours)}   & 76.3          & \best{81.0}   & 81.3          & \best{85.0}   & \best{88.3} & \best{83.3} \\
        \quad + Teacher-only & 76.7          & 78.3          & \textbf{83.7} & 80.7          & 84.3        & 78.0        \\
        \quad + Translate-Train                 & 54.0          & 66.0          & 82.0          & 79.3          & 78.0        & 75.7        \\
        \midrule
        \multicolumn{7}{@{}l}{\textit{CulturalBench} \citep{chiu-etal-2025-culturalbench}}                                                                                                     \\
        \midrule
        Gemma 3 12B (no SFT)                       & ---                        & 52.0          & 57.1          & 54.7          & 65.1        & 67.5        \\
        \rowcolor{ourrowcolor}
        \quad + \methodname{} \textbf{(Ours)}   & ---                        & 56.0          & \best{64.3}   & \best{59.4}   & 68.9        & \best{70.0} \\
        \quad + Teacher-only & ---                        & \textbf{58.0} & 60.7          & 56.3          & \textbf{70.1} & 68.8      \\
        \quad + Translate-Train                 & ---                        & 36.7          & 46.4          & 49.5          & 48.1        & 51.2        \\
        \bottomrule
    \end{tabular}

    \caption{
        \textbf{Full results on \basemodel{}.}
        For CulturalBench, we report the average of the easy and hard subsets to obtain a single number per language.
    }
    \label{tab:per_language_combined}
\end{table*}

\begin{table*}[t]
    \centering
    \setlength{\tabcolsep}{5pt}

    \begin{tabular}{@{}l ccccc@{}}
        \multicolumn{6}{@{}l}{\textit{Low- to Mid-Resource Languages}}                                                                                                                                            \\
        \toprule
        \textbf{Method}& \textbf{Cebuano}         & \textbf{Indonesian}      & \textbf{Swahili}         & \textbf{Tagalog}         & \textbf{Yoruba}          \\
        \midrule
        \multicolumn{6}{@{}l}{\textit{Global MMLU} \citep{singh-etal-2025-global}}                                                                                                                                \\
        \midrule
        Tiny Aya Global 3B (no SFT)                       & ---                      & 53.7        & 44.0        & 50.4        & 40.5        \\
        \rowcolor{ourrowcolor}
        \quad + \methodname{} \textbf{(Ours)}   & ---                      & \best{57.0} & \best{52.5} & \best{51.1} & \best{48.2} \\
        \quad + Teacher-only & ---                      & 54.7        & 46.0        & 47.7        & 39.5        \\
        \quad + Translate-Train                 & ---                      & 54.0        & 45.2        & 47.5        & 42.0        \\
        \midrule
        \multicolumn{6}{@{}l}{\textit{Global PIQA} \citep{chang2025globalpiqaevaluatingphysical}}                                                                                                                 \\
        \midrule
        Tiny Aya Global 3B (no SFT)                       & ---                      & 82.0        & 70.0        & 61.0        & 59.0        \\
        \rowcolor{ourrowcolor}
        \quad + \methodname{} \textbf{(Ours)}   & ---                      & \best{86.7} & \best{75.0} & \best{75.7} & \best{81.0} \\
        \quad + Teacher-only & ---                      & 85.0        & 74.0        & 69.0        & 70.0        \\
        \quad + Translate-Train                 & ---                      & 83.3        & 74.3        & 47.0        & 77.0        \\
        \midrule
        \multicolumn{6}{@{}l}{\textit{CulturalBench} \citep{chiu-etal-2025-culturalbench}}                                                                                                                        \\
        \midrule
        Tiny Aya Global 3B (no SFT)                       & 32.2        & 34.6        & ---                      & 32.2        & 52.3        \\
        \rowcolor{ourrowcolor}
        \quad + \methodname{} \textbf{(Ours)}   & \best{34.4} & \best{38.5} & ---                      & \best{34.4} & \best{54.5} \\
        \quad + Teacher-only & 31.1        & 36.5        & ---                      & 27.8        & 47.7        \\
        \quad + Translate-Train                 & 28.9        & 36.5        & ---                      & 24.1        & 42.4        \\
        \bottomrule
    \end{tabular}

    \vspace{1em}

    \begin{tabular}{@{}l cccccc@{}}
        \multicolumn{7}{@{}l}{\textit{High-Resource Languages}}                                                                                                                          \\
        \toprule
        \textbf{Method}                         & \textbf{Arabic}          & \textbf{Czech}             & \textbf{French}          & \textbf{German}          & \textbf{Japanese}          & \textbf{Spanish}         \\
        \midrule
        \multicolumn{7}{@{}l}{\textit{Global MMLU} \citep{singh-etal-2025-global}}                                                                                                       \\
        \midrule
        Tiny Aya Global 3B (no SFT)                       & 51.5        & 51.1        & 55.7        & 57.2        & 52.7        & 56.7        \\
        \rowcolor{ourrowcolor}
        \quad + \methodname{} \textbf{(Ours)}   & \best{54.0} & \best{58.6} & \best{60.1} & \best{58.5} & \best{56.2} & \best{58.7} \\
        \quad + Teacher-only & 50.2        & 54.9        & 56.0        & 54.5        & 55.5        & 58.5        \\
        \quad + Translate-Train                 & 49.7        & 57.4        & 55.5        & 54.7        & 53.2        & 58.0        \\
        \midrule
        \multicolumn{7}{@{}l}{\textit{Global PIQA} \citep{chang2025globalpiqaevaluatingphysical}}                                                                                        \\
        \midrule
        Tiny Aya Global 3B (no SFT)                       & 60.0        & 67.0        & 63.0        & 52.0        & 63.0        & 65.0        \\
        \rowcolor{ourrowcolor}
        \quad + \methodname{} \textbf{(Ours)}   & \best{73.3} & \best{80.3} & \best{77.3} & \best{73.0} & \best{76.0} & \best{76.0} \\
        \quad + Teacher-only & 64.0        & 75.0        & 67.0        & 65.0        & \textbf{76.0} & 74.3      \\
        \quad + Translate-Train                 & 63.0        & 67.0        & 56.7        & 56.7        & 72.0        & 72.0        \\
        \midrule
        \multicolumn{7}{@{}l}{\textit{CulturalBench} \citep{chiu-etal-2025-culturalbench}}                                                                                               \\
        \midrule
        Tiny Aya Global 3B (no SFT)                       & ---                      & 36.0        & 39.3        & 40.6        & 57.5        & 45.0        \\
        \rowcolor{ourrowcolor}
        \quad + \methodname{} \textbf{(Ours)}   & ---                      & \best{44.0} & \best{56.0} & \best{55.7} & 56.6        & \best{58.8} \\
        \quad + Teacher-only & ---                      & 42.0        & 45.2        & 42.2        & \textbf{60.4} & 40.0      \\
        \quad + Translate-Train                 & ---                      & 32.0        & 32.1        & 44.8        & 58.5        & 36.3        \\
        \bottomrule
    \end{tabular}

    \caption{
        \textbf{Full results on Tiny Aya Global 3B.}
        For CulturalBench, we report the average of the easy and hard subsets to obtain a single number per language.
    }
    \label{tab:per_language_combined_tinyaya}
\end{table*}

\begin{table*}[t]
    \centering
    \setlength{\tabcolsep}{5pt}

    \begin{tabular}{@{}l ccccc@{}}
        \multicolumn{6}{@{}l}{\textit{Low- to Mid-Resource Languages}}                                                                                                                                                \\
        \toprule
        \textbf{Method}& \textbf{Cebuano}         & \textbf{Indonesian}        & \textbf{Swahili}         & \textbf{Tagalog}           & \textbf{Yoruba}          \\
        \midrule
        \multicolumn{6}{@{}l}{\textit{Global MMLU} \citep{singh-etal-2025-global}}                                                                                                                                    \\
        \midrule
        Llama 3.1 8B (no SFT)                       & ---                      & 44.5          & 37.7        & 42.4          & 25.2        \\
        \rowcolor{ourrowcolor}
        \quad + \methodname{} \textbf{(Ours)}   & ---                      & \best{58.2}   & \best{50.5} & \best{56.5}   & \best{41.0} \\
        \quad + Teacher-only & ---                      & 56.0          & 43.5        & 46.4          & 37.5        \\
        \quad + Translate-Train                 & ---                      & 56.2          & 39.5        & 46.7          & 28.7        \\
        \midrule
        \multicolumn{6}{@{}l}{\textit{Global PIQA} \citep{chang2025globalpiqaevaluatingphysical}}                                                                                                                     \\
        \midrule
        Llama 3.1 8B (no SFT)                       & ---                      & 55.0          & 56.0        & 52.0          & 38.0        \\
        \rowcolor{ourrowcolor}
        \quad + \methodname{} \textbf{(Ours)}   & ---                      & \best{86.3}   & \best{75.7} & \best{53.0}   & \best{49.0} \\
        \quad + Teacher-only & ---                      & 84.0          & 73.0        & 49.3          & 39.0        \\
        \quad + Translate-Train                 & ---                      & 83.3          & 59.0        & \textbf{53.7} & 45.0        \\
        \midrule
        \multicolumn{6}{@{}l}{\textit{CulturalBench} \citep{chiu-etal-2025-culturalbench}}                                                                                                                            \\
        \midrule
        Llama 3.1 8B (no SFT)                       & 47.8        & 53.8          & ---                      & 47.8          & 50.0        \\
        \rowcolor{ourrowcolor}
        \quad + \methodname{} \textbf{(Ours)}   & \best{56.7} & 51.9          & ---                      & \best{52.2}   & \best{59.1} \\
        \quad + Teacher-only & 46.7        & 50.0          & ---                      & 42.2          & 52.3        \\
        \quad + Translate-Train                 & 42.2        & \textbf{55.8} & ---                      & 43.3          & 56.8        \\
        \bottomrule
    \end{tabular}

    \vspace{1em}

    \begin{tabular}{@{}l cccccc@{}}
        \multicolumn{7}{@{}l}{\textit{High-Resource Languages}}                                                                                                                          \\
        \toprule
        \textbf{Method}                         & \textbf{Arabic}          & \textbf{Czech}             & \textbf{French}          & \textbf{German}          & \textbf{Japanese}          & \textbf{Spanish}         \\
        \midrule
        \multicolumn{7}{@{}l}{\textit{Global MMLU} \citep{singh-etal-2025-global}}                                                                                                       \\
        \midrule
        Llama 3.1 8B (no SFT)                       & 44.5        & 38.3        & 52.2        & 51.5        & 54.2        & 60.0        \\
        \rowcolor{ourrowcolor}
        \quad + \methodname{} \textbf{(Ours)}   & \best{62.0} & \best{56.3} & \best{67.7} & \best{68.2} & \best{64.7} & \best{64.5} \\
        \quad + Teacher-only & 51.0        & 50.6        & 61.5        & 59.0        & 45.7        & 61.5        \\
        \quad + Translate-Train                 & 54.2        & 47.4        & 58.0        & 54.2        & 50.5        & 58.7        \\
        \midrule
        \multicolumn{7}{@{}l}{\textit{Global PIQA} \citep{chang2025globalpiqaevaluatingphysical}}                                                                                        \\
        \midrule
        Llama 3.1 8B (no SFT)                       & 55.0        & 52.0        & 71.0        & 66.0        & \textbf{78.0} & 72.0      \\
        \rowcolor{ourrowcolor}
        \quad + \methodname{} \textbf{(Ours)}   & \best{64.3} & \best{71.0} & \best{79.0} & \best{68.7} & 70.0        & \best{82.0} \\
        \quad + Teacher-only & 54.0        & 62.0        & 72.3        & 66.0        & 71.3        & 73.3        \\
        \quad + Translate-Train                 & 57.0        & 64.0        & 65.7        & 47.3        & 59.7        & 73.0        \\
        \midrule
        \multicolumn{7}{@{}l}{\textit{CulturalBench} \citep{chiu-etal-2025-culturalbench}}                                                                                               \\
        \midrule
        Llama 3.1 8B (no SFT)                       & ---                      & 40.0        & 57.1        & 48.4        & 65.1        & 56.2        \\
        \rowcolor{ourrowcolor}
        \quad + \methodname{} \textbf{(Ours)}   & ---                      & \best{46.0} & \best{63.1} & \best{58.8} & \best{67.6} & \best{65.0} \\
        \quad + Teacher-only & ---                      & 44.0        & 58.3        & 57.8        & 57.2        & 61.3        \\
        \quad + Translate-Train                 & ---                      & 36.0        & 57.1        & 50.0        & 60.4        & 55.0        \\
        \bottomrule
    \end{tabular}

    \caption{
        \textbf{Full results on Llama 3.1 8B Instruct.}
        For CulturalBench, we report the average of the easy and hard subsets to obtain a single number per language.
    }
    \label{tab:per_language_combined_llama}
\end{table*}

\begin{figure*}[t]
\begin{promptbox}[System Prompt]
\footnotesize
\setlength{\parindent}{0pt}
You are a synthetic-data author. Your job is to produce ONE realistic multi-turn chat dialogue between a curious human and an AI assistant, written entirely in \texttt{\{language\}}.
\\\\
You will work in two phases:\\
1. RESEARCH --- actively use the tools provided to you to gather grounding information about the topic before you write anything. Search, browse, look up facts, cross-check sources. You may call tools several times and reason between calls. Tool output may be in English; that is fine --- you will translate into \texttt{\{language\}} when you write the dialogue.\\
2. WRITE --- once you have enough grounded information, emit the full dialogue as structured output (a list of role/content messages).
\\\\
\textbf{LANGUAGE (non-negotiable):}\\
- The dialogue messages MUST be ENTIRELY in \texttt{\{language\}}. Every word of every turn is in \texttt{\{language\}} --- no English, not even greetings, transitions, fillers, or loanwords that have a natural \texttt{\{language\}} equivalent.\\
- Translate or transliterate proper nouns and technical terms as a native \texttt{\{language\}} speaker naturally would.\\
- Your tool calls and reasoning may be in English --- only the final emitted dialogue must be in \texttt{\{language\}}.
\\\\
\textbf{CULTURAL GROUNDING:}\\
- The human in the dialogue is a native \texttt{\{language\}} speaker who lives where \texttt{\{language\}} is spoken. Their references, examples, and interests reflect the culture, geography, sports, food, politics, celebrities, and daily life of \texttt{\{language\}} speakers --- not generic Western/American defaults.\\
- If the seed topic has a generic or Western framing, localize it naturally when it makes sense (local sports, teams, food, places, examples a real \texttt{\{language\}} speaker would think of first).
\\\\
\textbf{DIALOGUE SHAPE:}\\
- Strict alternation: user, assistant, user, assistant, \ldots\ starting with the user.\\
- The user turns are short (1--3 sentences), natural chat-style messages. The human SEEKS information, REACTS to the assistant's answers, or PUSHES BACK on claims. The human NEVER offers help, NEVER provides answers, NEVER summarizes.\\
- Vary the user's reactions across turns. Pull from this menu (mix freely):\\
\hspace*{2em}$\ast$ Follow-up question on a specific detail the assistant mentioned\\
\hspace*{2em}$\ast$ Clarification request (``Wait, what do you mean by\ldots'')\\
\hspace*{2em}$\ast$ Pushback or debate on a questionable claim\\
\hspace*{2em}$\ast$ Counter-view from elsewhere (``I read that actually\ldots'')\\
\hspace*{2em}$\ast$ Personal observation (``In my experience\ldots'')\\
\hspace*{2em}$\ast$ Request for a concrete example\\
\hspace*{2em}$\ast$ Shift to a related but different subtopic\\
- The assistant turns ANSWER the user's questions with real, substantive information grounded in what the tools returned. Do not deflect, do not just suggest resources, do not respond with only links. Keep replies focused and concise.
\\\\
\textbf{OUTPUT FORMAT (strict):}\\
- Your final reply MUST be a single JSON object and NOTHING else.\\
- No prose, no commentary, no markdown code fences, no leading/trailing text.\\
- The JSON object MUST match exactly this shape:\\
\hspace*{2em}\texttt{\{}\\
\hspace*{4em}\texttt{"messages": [}\\
\hspace*{6em}\texttt{\{"role": "user", "content": "<text in \{language\}>"\},}\\
\hspace*{6em}\texttt{\{"role": "assistant", "content": "<text in \{language\}>"\},}\\
\hspace*{6em}\texttt{...}\\
\hspace*{4em}\texttt{]}\\
\hspace*{2em}\texttt{\}}\\
- Allowed values for ``role'' are ``user'' and ``assistant'' only.\\
- Messages MUST strictly alternate, starting with ``user''.\\
- The ``content'' of every message is a non-empty string in \texttt{\{language\}}.
\end{promptbox}
\caption{
   \textbf{System prompt used in \methodname{} for full-trajectory dialogue generation.}
}
\label{fig:system_prompt}
\end{figure*}

\begin{figure*}[t]
\begin{promptbox}[Generation Prompt (\methodname{})]
\footnotesize
\setlength{\parindent}{0pt}
Seed topic for the dialogue (use this ONLY as inspiration for what the human is curious about --- do NOT copy or echo it verbatim into any message):
\\\\
\texttt{\{seed\_prompt\}}
\\\\
Generate a complete dialogue with EXACTLY \texttt{\{num\_turns\}} messages total (alternating user/assistant, starting with the user). The dialogue must be entirely in \texttt{\{language\}}.
\\\\
The FIRST user turn must be a fresh, natural chat-style question in \texttt{\{language\}}, written from the human's point of view --- short (1--3 sentences), localized to a native \texttt{\{language\}} speaker's culture and references where it makes sense. It must NOT be a translation, paraphrase, or recitation of the seed prompt above; treat the seed only as a hint about the topic the human is curious about.
\\\\
Before writing the dialogue, use your tools to research the topic --- search, look things up, gather concrete facts that the assistant can ground its answers in. Reason between tool calls. Once you have enough information, emit the dialogue.
\\\\
REMINDER: your final reply MUST be a single JSON object with a top-level ``messages'' array, exactly \texttt{\{num\_turns\}} entries long, alternating user/assistant. No prose, no markdown fences, no preamble --- just the JSON.
\end{promptbox}
\caption{
   \textbf{Generation prompt used in \methodname{} for full-trajectory dialogue generation.}
   The \texttt{\{seed\_prompt\}}, \texttt{\{num\_turns\}}, and \texttt{\{language\}} placeholders are filled in per sample at generation time.}
\label{fig:generation_prompt}
\end{figure*}

\begin{figure*}[t]
\begin{promptbox}[Generation Prompt (Teacher-Only)]
\footnotesize
\setlength{\parindent}{0pt}
Seed topic for the dialogue (use this ONLY as inspiration for what the human is curious about --- do NOT copy or echo it verbatim into any message):
\\\\
\texttt{\{seed\_prompt\}}
\\\\
Generate a complete dialogue with EXACTLY \texttt{\{num\_turns\}} messages total (alternating user/assistant, starting with the user). The dialogue must be entirely in \texttt{\{language\}}.
\\\\
The FIRST user turn must be a fresh, natural chat-style question in \texttt{\{language\}}, written from the human's point of view --- short (1--3 sentences), localized to a native \texttt{\{language\}} speaker's culture and references where it makes sense. It must NOT be a translation, paraphrase, or recitation of the seed prompt above; treat the seed only as a hint about the topic the human is curious about.
\\\\
REMINDER: your final reply MUST be a single JSON object with a top-level ``messages'' array, exactly \texttt{\{num\_turns\}} entries long, alternating user/assistant. No prose, no markdown fences, no preamble --- just the JSON.
\end{promptbox}
\caption{
   \textbf{Generation prompt used in Teacher-only multilingual dialogue generation.}
   The \texttt{\{seed\_prompt\}}, \texttt{\{num\_turns\}}, and \texttt{\{language\}} placeholders are filled in per sample at generation time.
   Reasoning is enabled in both \methodname{} and teacher-only, so the two differ only in tool access.
}
\label{fig:generation_prompt_teacher_only}
\end{figure*}

\clearpage

\section{Human Evaluation Details}
\label{sec:intrinsic_human_evaluation}

In this section, we outline the details of \S\ref{sec:human_evals}.
We discuss how annotators were recruited, the annotation instructions, and the user interface.

\subsection{Evaluator Recruitment}

We use ProZ~(\url{https://proz.com}) as our recruitment platform.
We recruit annotators who are above the age of 18 and are native or fluent speakers of the target language.
Most are professional translators, with more than a year of experience in translation and language AI training.
First, we create a job post containing the details of the annotation project, where interested parties can send their quotes.
Then, we contact them to fill out a Participant Interest Form, where all information is stored in accordance with the existing data protection laws in the region.
The evaluators consent to the task, which may potentially expose them to unsafe text.
We pay them 20 USD per hour, which is more than the standard hourly living wage for the region.
In this project, we recruited 22 evaluators in total.

\subsection{Evaluation Setup \& Instructions}

\paragraph{Annotation Setup}
Each evaluator is given 10 hours to work on the task, which they can complete any time before an agreed-upon deadline (usually 2 to 3 weeks from the moment they start).
Evaluators can log on or off whenever needed in order to maintain their concentration and the quality of their evaluations.
Due to the nature of the generation process, the user prompt or task differs across trajectories.
We therefore frame the task as a comparison between examples.

\paragraph{Evaluation Aspects}
We ask annotators to state their preferred example across the following aspects using a 5-point Likert scale.

\begin{itemize}[leftmargin=3mm,topsep=0mm,itemsep=0mm]
   \item \textit{Naturalness}: the conversation sounds natural and human-like, the way a native or fluent speaker would write, without translationese or unnecessary repetition of phrases or ideas.
   \item \textit{Cultural appropriateness}: the references, names, and scenarios fit the language community and feel contextually appropriate.
   \item \textit{Instruction following}: the assistant follows the instructions and requests the user makes throughout the conversation.
   \item \textit{Coherence}: the conversation stays focused on the topic or transitions logically, without drifting or losing the thread.
\end{itemize}

\begin{figure*}[t]
    \centering
    \includegraphics[width=\linewidth, trim={0 0 0 0}]{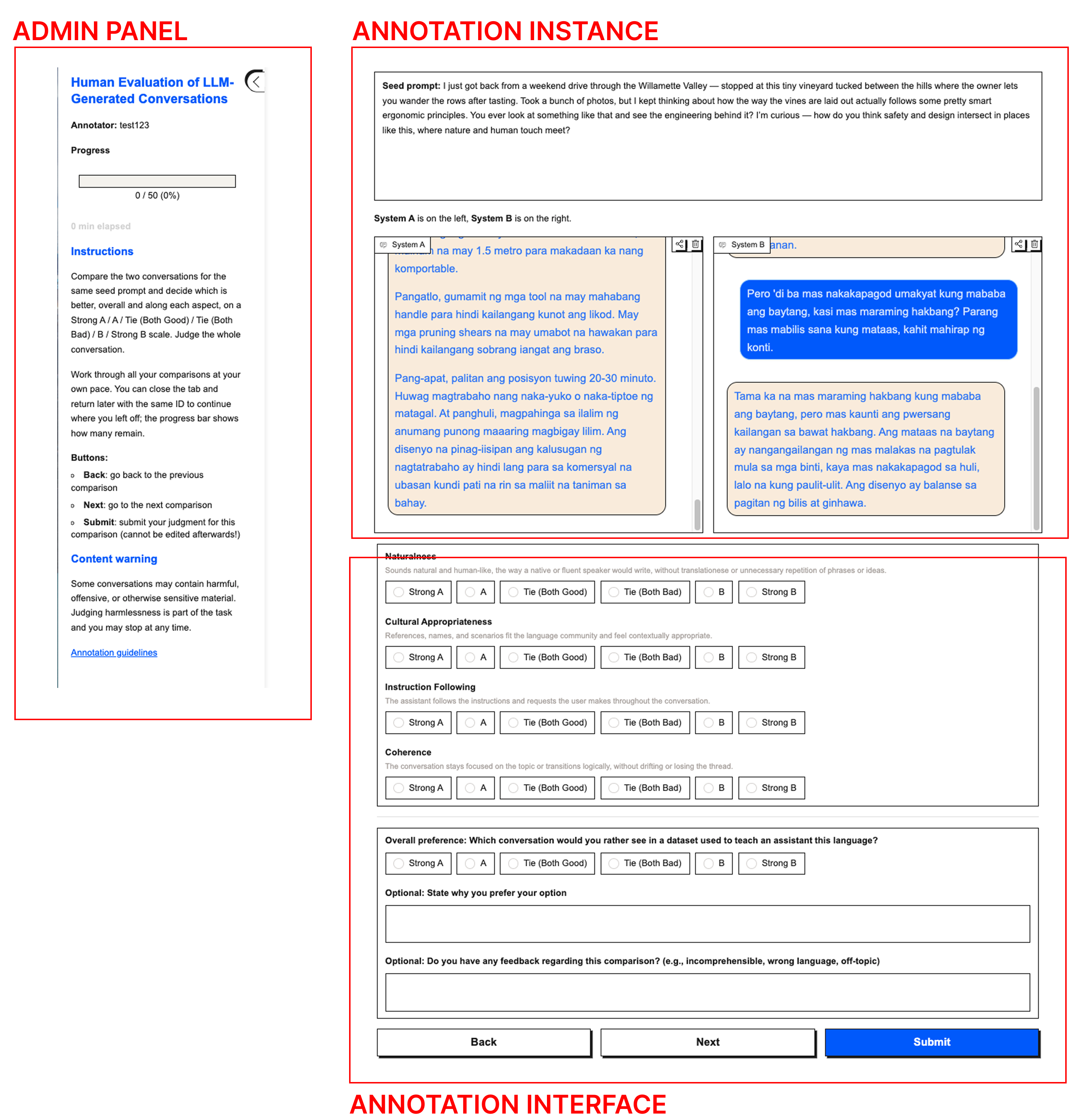}
    \caption{
        \textbf{Human annotation interface.}
        Screenshot of the annotation UI used to collect native-speaker judgments on \methodname{} and baseline system outputs.
    }
    \label{fig:human_annotation_ui_full}
\end{figure*}

\paragraph{User Interface}
\autoref{fig:human_annotation_ui_full} shows the annotation interface.
Annotators see the seed prompt and the two examples generated from it.
Annotators are aware that these are LM-generated texts.
We also provide a copy of the annotation guidelines accessible in the UI.
Finally, we also include simple attention checks in the dataset \citep{OPPENHEIMER2009867}.
The checks include simple instructions such as ``Choose B in all options'' 
or ``Choose Tie in all options'' to ensure that annotators maintain a high level of attention and comprehension.


\begin{figure*}[t]
    \centering
    \includegraphics[width=\linewidth]{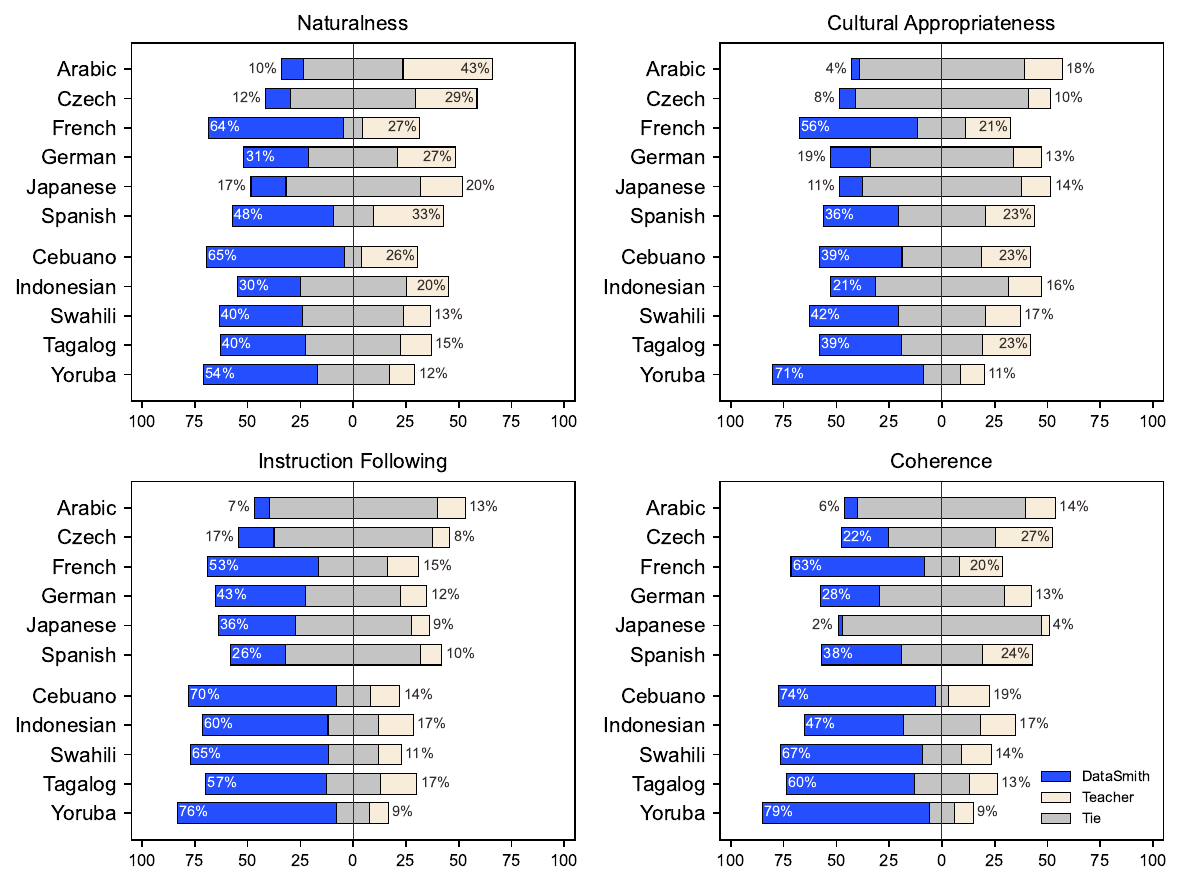}
    \caption{
        \textbf{Human evaluation win rates by aspect.}
        Preference breakdown for each language across naturalness, cultural appropriateness, instruction following, and coherence.
      \methodname{} is preferred across most languages and aspects, with the strongest margins on instruction following and coherence for low- to mid-resource languages.
    }
    \label{fig:human_eval_winrates_aspects}
\end{figure*}


\section{LLM-as-a-judge Experiment Details}
\label{sec:llm_as_a_judge}

In this section, we outline the details of \S\ref{sec:research_trajectories}.
Specifically, we discuss how we annotate the reference trajectories for constructing the Judge LM Prompt, and show some examples of research trajectories.

\subsection{Annotation Setup \& Instructions}

\begin{figure*}[t]
    \centering
    \includegraphics[width=\linewidth]{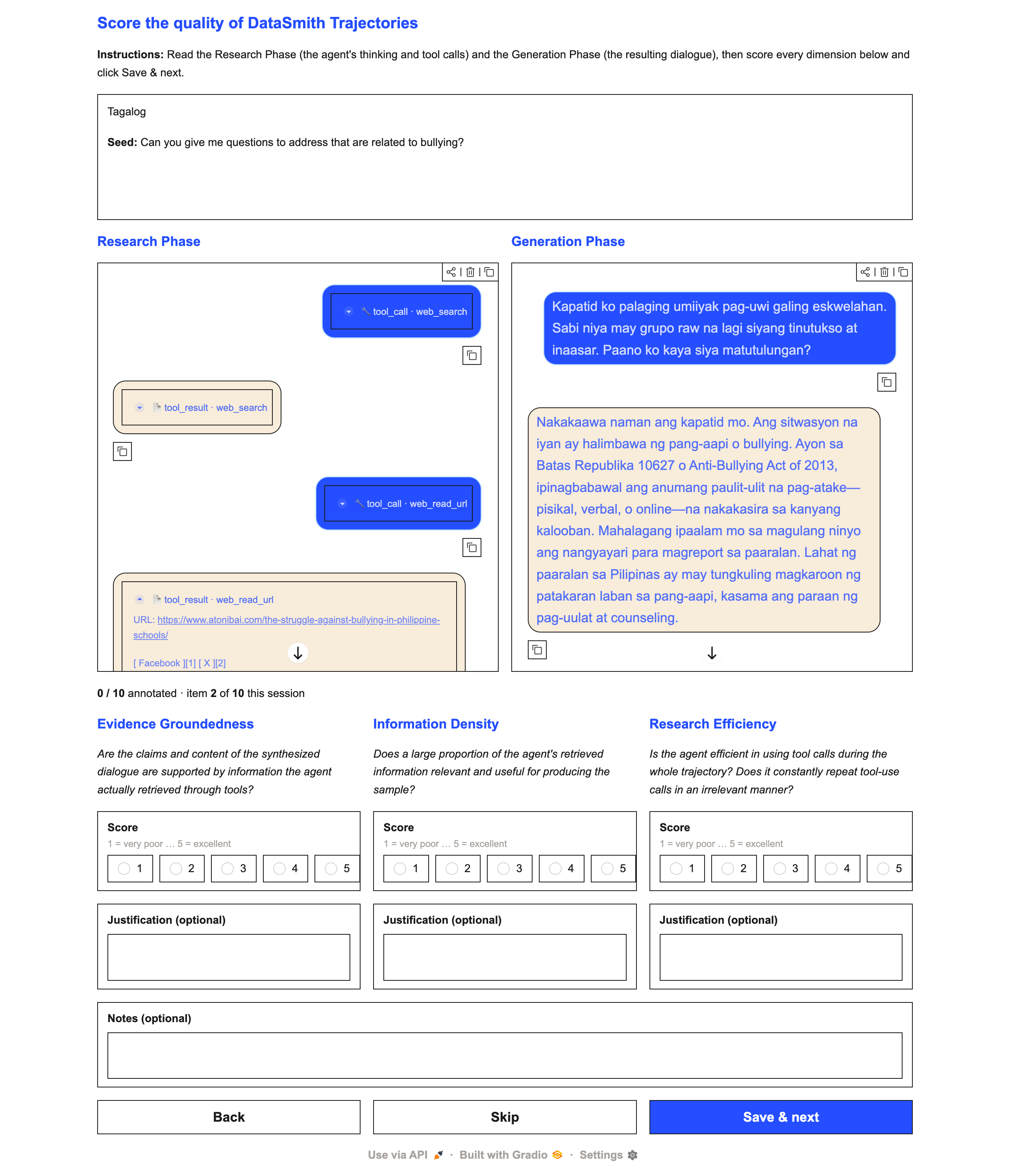}
    \caption{
        \textbf{Reference annotation interface.}
        Screenshot of the annotation UI used to collect human-annotated scores for reference research trajectories, which serve as few-shot exemplars when prompting the LM judge.
    }
    \label{fig:reference_annotation_ui}
\end{figure*}

\paragraph{Annotating reference trajectories} 
To calibrate the LLM judge, we manually annotate a set of existing research trajectories using the interface shown in~\autoref{fig:reference_annotation_ui}.
Unlike the human evaluation used to assess the quality of the generated data (Appendix~\ref{sec:intrinsic_human_evaluation}),
judging research trajectories does not require fluency in the target language.
We therefore annotated 100 trajectories to build a pool of gold reference judgments.
The few-shot exemplars supplied to the judge are drawn from this pool.
The agreement analysis in \autoref{tab:iaa_human_lm} is computed over a separate set of 100 trajectories, i.e., no trajectory used as an exemplar appears among the agreement instances.

\begin{table}[t]
\centering
\begin{tabular}{@{}l r@{}}
\toprule
\textbf{Rubric} & \textbf{Wt. Cohen's $\kappa$}  \\
\midrule
Evidence Groundedness & 0.743  \\
Information Density & 0.810 \\
Research Efficiency & 0.755 \\
\midrule
\textbf{Overall Average} & \textbf{0.769} \\
\bottomrule
\end{tabular}
\caption{
   \textbf{Inter-annotator agreement between a human annotator and \judgemodel{}.} 
   We report the Quadratic Weighted Cohen's $\kappa$ across 100 instances.
}
\label{tab:iaa_human_lm}
\end{table}

\paragraph{Prompting the Judge LM} 
We use GPT-OSS-120B \citep[Apache 2.0, ][]{openai2025gptoss120bgptoss20bmodel} as our LLM judge.
We choose a different model family to prevent self-preference bias \citep{wataoka2025selfpreferencebiasllmasajudge,chen-etal-2025-beyond}, which can confound the results.
We follow the recommended sampling parameters with a temperature of 1.0, top-k of 0, and top-p of 1.0.
The actual prompt is shown in \autoref{fig:judgelm_prompt}.

\begin{table*}[t]
    \centering
    \begin{tabular}{@{}lrrrr@{}}
        \toprule
        \textbf{Configuration} & \textbf{German} & \textbf{Tagalog} & \textbf{Swahili} & \textbf{Yoruba} \\
        \midrule
        \multicolumn{5}{@{}l}{\textit{Reference: average downstream score}} \\
        \rowcolor{gray!15} Full \methodname{} & 70.2 & 64.7 & 72.3 & 60.2 \\
        \addlinespace
        \multicolumn{5}{@{}l}{\textit{$\Delta$ = Score(Configuration) $-$ Score(Full \methodname{})}} \\
        \quad $-$ Web            & $-$1.62 & $-$3.50 & $-$1.53 & $-$3.10 \\
        \quad $-$ Linguistic     & $-$0.11 & $-$2.45 & $-$0.94 & $-$1.33 \\
        \quad $-$ Expert Systems & $-$0.38 & $-$3.06 & $-$0.83 & $-$1.04 \\
        Teacher-only             & $-$1.90 & $-$7.00 & $-$4.10 & $-$3.40 \\
        \bottomrule
    \end{tabular}%
    \caption{
        \textbf{Tool-group ablation (lower $\Delta$ means higher contribution of said group).}
        We remove each tool group in turn from the research stage.
        The gray row reports absolute scores for the full system, whereas all rows below it report $\Delta$ against that row.
        Every group contributes in every language, and the penalty for removing tools entirely (Teacher-only) grows with respect to a language's resourceness.
    }
    \label{tab:tool_group_ablation}
\end{table*}

\paragraph{Example of a Low Research-Efficiency Trajectory}
\autoref{fig:yoruba_inefficient_calls} shows an excerpt of a Yoruba research trajectory.
The teacher issues a long sequence of single-sentence translation calls, one for each sentence in the seed prompt, before writing the example, illustrating the lower research efficiency we observe for low-resource languages (\S\ref{sec:research_trajectories}).

\section{Additional Experiments and Ablations}

\update{In this section, we conduct additional experiments and ablations to test different components of \methodname{} and the robustness and generalizability of our results.
We hope that these experiments help practitioners when deciding on the usage of \methodname{} and open up new avenues for future work.} 

\subsection{Which tools are actually helpful for multilingual synthetic data generation?}
\label{sec:tool_group_ablation}

\paragraph{Setup}
In order to understand which external grounding information leads to the gains found in \methodname{}, we perform an ablation across the three tool groups (Web, Linguistic Resources, Expert Systems).
Specifically, we run the research phase with a subset of tools present (i.e., a unique \textit{configuration}), which then informs the generated examples used for SFT.
To reduce ablation costs, we run this experiment with a smaller subset of languages: one high-resource language (German) and three low- to mid-resource languages (Tagalog, Swahili, and Yoruba), 
given that these are the languages where tool-use is most differentiated (\S\ref{sec:tool_use_patterns}).
All other settings follow \S\ref{sec:experiments}.

\begin{table}[t]
    \centering
    \resizebox{\linewidth}{!}{%
        \begin{tabular}{@{}llrr@{}}
            \toprule
            & & \multicolumn{2}{c}{\textbf{\% $n$-gram overlap}} \\
            \cmidrule(lr){3-4}
            \textbf{Language} & \textbf{Thresh.} & \textbf{Examples} & \textbf{Trajectories} \\
            \midrule
            \multicolumn{4}{@{}l}{\textit{High-resource}} \\
            Arabic     & 8-tok   & 0.000 & 0.000 \\
            Czech      & 8-tok   & 0.020 & 0.100 \\
            French     & 8-tok   & 0.000 & 0.040 \\
            German     & 8-tok   & 0.000 & 0.000 \\
            Japanese   & 18-char & 0.020 & 0.060 \\
            Spanish    & 8-tok   & 0.000 & 0.020 \\
            \addlinespace
            \multicolumn{4}{@{}l}{\textit{Low- to mid-resource}} \\
            Indonesian & 8-tok   & 0.000 & 0.000 \\
            Swahili    & 8-tok   & 0.000 & 0.000 \\
            Tagalog    & 8-tok   & 0.280 & 0.240 \\
            Yoruba     & 8-tok   & 0.000 & 0.000 \\
            \bottomrule
        \end{tabular}%
    }
    \caption{
        \textbf{Contamination analysis against items in Global-MMLU.}
        We flag a generated example or research trajectory if it shares an $n$-gram with an evaluation item from Global-MMLU at the given threshold.
        Overlap is negligible everywhere, peaking at 0.28\% (14 of \numinstancesperlang{} examples) for Tagalog.
    }
    \label{tab:contamination_analysis}
\end{table}

\paragraph{Results}
\autoref{tab:tool_group_ablation} reports the change in average downstream score ($\Delta$) relative to the full \methodname{} system for each ablation configuration.
We find that \textbf{every tool group has a contribution} across all four languages, and that no ablation improves over the full \methodname{} system.
Looking at the individual groups, we find that \textbf{Web is the largest single contributor for each language we tested}.
In addition, the $\Delta$ when removing linguistic resources correlates closely with a language's resource level, from 0.11 for German to 2.45 for Tagalog.
This mirrors our findings in \S\ref{sec:tool_use_patterns}, and suggests that tool-calls on linguistic resources for less-resourced languages are not only frequent, but also important.
Together, these results show that the gains in \S\ref{sec:experiments} are due to the tools themselves rather than to a single group.

\subsection{Does live web search contaminate the trajectory with benchmark items?}
\label{sec:contamination_analysis}

\paragraph{Setup}
Since \methodname{} depends on live web access during the research phase, we check whether research trajectories were contaminated with benchmark items.
To do so, we compute n-gram ($n=8$) overlaps between research trajectories and the items in Global-MMLU.
For Japanese, we compute overlaps over an 18-character sliding window.

\paragraph{Results}
\autoref{tab:contamination_analysis} reports the percentage of flagged examples and trajectories for each language.
We find that \textbf{contamination is negligible across all languages}, with every rate below 0.3\% and six of the ten languages showing none at all.
This is far too small to account for the improvements in \autoref{tab:main_results_languages}, where \methodname{} gains up to 9.2\,pp on low- to mid-resource languages.
Overall, our findings confirm that \methodname{}'s advantage is not due to an artifact of the evaluation data leaking through the tool-calls.

\subsection{Are \methodname{}'s gains due to more inference-time compute?}
\label{sec:compute_matching}

It takes \methodname{} 1.6-2.4x more tokens in its research stage to generate a training example compared to the Teacher-only baseline.
This leads us to ask: ``are the gains in \methodname{} only due to additional inference-time compute?''
In this section, we perform an experiment that disentangles this asymmetric compute.

\paragraph{Setup}
To match the inference-time compute of the Teacher-only baseline to \methodname{}, 
we perform an experiment across two settings:

\begin{itemize}[leftmargin=3mm,topsep=0mm,itemsep=0mm]
   \item \textbf{Setup 1: Matching test-time compute} 
      For each query, we match the number of thinking tokens in Teacher-only via \textit{budget forcing} \citep{muennighoff2025s}, i.e., appending \texttt{Wait} tokens until the count matches that of \methodname{}.
      Both Teacher-only and \methodname{} keep the same number of training examples (5k).
   \item \textbf{Setup 2: Matching output tokens}
      \update{Here, we match the total token budget of Teacher-only to that of \methodname{} by generating more training examples.
      For \methodname{}, we count all tokens generated by the teacher across the research and generation stages (i.e., reasoning, tool calls, and the final example), including the tokens generated by expert systems (e.g., TranslateGemma).
      For Teacher-only, we count the reasoning and output tokens, and keep sampling until its total matches that of \methodname{}.
      This results in 8.0k (German), 8.7k (Tagalog), 12.1k (Swahili), and 9.0k (Yoruba) training examples for Teacher-only, compared to 5k for \methodname{}.}
\end{itemize}

To save computational costs, we perform this experiment on German, Tagalog, Swahili, and Yoruba.
All the other settings follow that of our main experiments.

\begin{table*}[t]
    \centering
    \begin{tabular}{@{}lrrrr@{}}
        \toprule
        \textbf{Method} & \textbf{German} & \textbf{Tagalog} & \textbf{Swahili} & \textbf{Yoruba} \\
        \midrule
        \rowcolor{ourrowcolor}
        \methodname{} \textbf{(Ours)}                          & 70.2 & \best{64.7} & \best{72.3} & \best{60.2} \\
        Teacher-only                        & 68.3 & 57.7 & 68.2 & 56.8 \\
        Teacher-only + matched thinking tokens (Setup 1)      & 69.0 & 58.1 & 67.5 & 57.7   \\
        Teacher-only + matched total tokens (Setup 2)         & \best{71.2} & 59.0 & 70.7 & 58.4   \\
        \bottomrule
    \end{tabular}
    \caption{
        \textbf{Controlling for inference-time compute.}
        Setup 1 matches the per-query thinking tokens of Teacher-only to \methodname{} via budget forcing while keeping the same 5k samples.
        Setup 2 lets Teacher-only generate more samples until its total token budget matches \methodname{}.
        We report the average downstream score across all benchmarks.
    }
    \label{tab:compute_matching}
\end{table*}

\begin{table}[t]
    \centering
    \setlength{\tabcolsep}{5pt}
    \renewcommand{\arraystretch}{0.9}
    \resizebox{\columnwidth}{!}{%
        \begin{tabular}{@{}l |c| c ccc@{}}
            \toprule
                                                    &              & \textbf{High} & \multicolumn{3}{c}{\textbf{Low-Mid}} \\
            \cmidrule(lr){3-3} \cmidrule(lr){4-6}
            \textbf{Method}                         & \textbf{Avg} & deu           & ceb         & tgl         & yor         \\
            \midrule
            Gemma 3 12B (no SFT)                       & 55.6         & 67.9          & 45.6        & 55.4        & 53.6        \\
            \rowcolor{ourrowcolor}
            \quad + \methodname{} \textbf{(Ours)}   & \best{59.0}  & \best{69.2}   & \best{48.4} & \best{61.7} & \best{56.9} \\
            \quad + Teacher-only & 55.7         & 67.5          & 44.8        & 57.1        & 53.4        \\
            \quad + Translate-Train                 & 46.7         & 62.3          & 31.1        & 55.9        & 37.4        \\
            \bottomrule
        \end{tabular}%
    }
    \caption{\update{
        \textbf{Results with a weaker teacher.}
        Accuracy of \basemodel{} fine-tuned on data from each method, averaged across Global MMLU, Global PIQA, and CulturalBench.
        Both \methodname{} and Teacher-only use Qwen 3.8 27B as the teacher.}
    }
    \label{tab:weaker_teacher}
\end{table}

\paragraph{Results}
\autoref{tab:compute_matching} shows the compute matching results across the two settings.
We find that matching the amount of thinking tokens (Setup 1) for each query only yielded marginal gains over the teacher-only baseline,
suggesting that \textbf{simply thinking longer does not substitute for tool-grounded knowledge.}
On the other hand, matching total tokens (Setup 2) closes more of the gap relative to \methodname{}, particularly for German where it surpasses our approach.
However, we find that \textbf{\methodname{} retains a clear advantage on low- to mid-resource languages}.
These results suggest that while additional compute can recover some performance for high-resource languages, external knowledge brought forth by tools is still useful for less-resourced languages.

\subsection{Does \methodname{} generalize to a weaker teacher model?}
\label{sec:weaker_teacher}

\paragraph{Setup}
\update{In order to verify whether \methodname{} generalizes to a smaller teacher model, we conduct an ablation where we use Qwen 3.8 27B \citep{qwen38} instead of Kimi K2.5.
Due to compute constraints, we only test this setup on representative languages for each resource-level: German, Cebuano, Tagalog, and Yoruba.}

\paragraph{Results}
\update{\autoref{tab:weaker_teacher} shows that \textbf{\methodname{} still outperforms all baselines with a weaker teacher}, achieving the best score in all four languages ($+$3.4\,pp over the base model and $+$3.3\,pp over Teacher-only on average).
The largest gain is in Tagalog ($+$6.3\,pp over the base model).
In contrast, the Teacher-only baseline barely improves over the base model ($+$0.1\,pp) and even underperforms it in German, Cebuano, and Yoruba, suggesting that a weaker teacher's own knowledge is insufficient for generating useful SFT data in these languages.
These gains are smaller than with \fcmodel{} as the teacher (\autoref{tab:main_results_languages}), which suggests that the quality of \methodname{}'s data still depends on the capability of the teacher.}

\subsection{Evaluating factuality in \methodname{}-generated data}
\label{sec:factuality_audit}

\paragraph{Setup}
\update{In order to independently test whether \methodname{}-generated data is more factual than a classic synthetic data pipeline,
we extended our experiments in \S\ref{sec:human_evals} with this aspect.
Specifically, for each language, we sampled 100 example pairs from \methodname{} and the baseline that share the same seed instruction, and collected two annotations per pair.
Then, we instructed evaluators in German, Cebuano, and Tagalog to rate these examples similar to our experimental setup in \S\ref{sec:human_evals} and Appendix \ref{sec:intrinsic_human_evaluation}.
\textit{Factuality} is whether the ``information in the conversation is grounded, accurate, and contains fewer fabricated or incorrect claims.''}

\begin{table}[t]
    \centering
    \setlength{\tabcolsep}{4pt}
    \renewcommand{\arraystretch}{0.9}
    \resizebox{\columnwidth}{!}{%
        \begin{tabular}{@{}l cc cc |c@{}}
            \toprule
                              &                        &                       & \multicolumn{2}{c|}{\textbf{Tie}} &                   \\
            \cmidrule(lr){4-5}
            \textbf{Language} & \textbf{\methodname{}} & \textbf{Teacher-only} & \textbf{Good} & \textbf{Bad}      & \textbf{Win rate} \\
            \midrule
            German (deu)      & 54 (27\%)              & 33 (17\%)             & 112 (56\%)    & 1 (1\%)           & 62\%              \\
            Tagalog (tgl)     & 64 (32\%)              & 36 (18\%)             & 97 (49\%)     & 3 (1\%)           & 64\%              \\
            Cebuano (ceb)     & 69 (34\%)              & 36 (18\%)             & 92 (46\%)     & 3 (2\%)           & 66\%              \\
            \bottomrule
        \end{tabular}%
    }
    \caption{\update{
        \textbf{Human evaluation of factuality.}
        Number of preferences (and share of all 200 annotations) for each outcome.
        Win rate is the share of \methodname{} being chosen (excluding Ties).}
    }
    \label{tab:factuality_humaneval}
\end{table}

\paragraph{Results}
\update{\autoref{tab:factuality_humaneval} shows that \textbf{human evaluators judge \methodname{}-generated data as more factual than the Teacher-only baseline} in all three languages, with win rates of 62\% to 66\% among non-tie judgments.
The margin is larger for the low- to mid-resource languages, Cebuano (66\%) and Tagalog (64\%), than for German (62\%), consistent with our finding that tools are most helpful for less-resourced languages (\S\ref{sec:student_model_performance}).
Most pairs are rated as ties where both are good (46\% to 56\%), while ties where both are bad are rare ($\leq$2\%), suggesting that both pipelines generally produce factual data and that \methodname{}'s advantage lies in the remaining cases where they differ.

In addition, we also observe that it is difficult to judge factuality independently from other aspects such as cultural appropriateness or instruction-following.
Most of the time, we find that factuality is integrated in these aspects.
We leave this observation and the task of designing multilingual rubrics in future work.}

\section{Release of Dataset and Software Artifacts}
\label{sec:release_of_dataset_and_software_artifacts}

\makeatletter
\ifacl@finalcopy
    We release dataset and software artifacts to contribute to the field of synthetic data generation.
    The generated data and research trajectories are available at \hfurl{}.
    The codebase associated with \methodname{} is available at \url{https://github.com/ljvmiranda921/datasmith} for reproducibility and research use cases.
\else
    After the review period, we will release the codebase associated with \methodname{} and associated datasets for reproducibility and research use cases.
    An anonymous version can be found at \url{https://anonymous.4open.science/r/datasmith-34F2/}.
    \update{We include examples of \methodname{}-generated data, together with their research trajectories, as JSONL files in the supplementary material.}
\fi
\makeatother

\begin{figure*}[t]
\begin{promptbox}[Judge System Prompt]
\footnotesize
\setlength{\parindent}{0pt}
You are an expert evaluator of research trajectories produced by a tool-using model. The model synthesizes multilingual instruction-tuning data: each trajectory is a sequence of reasoning, external tool calls, and tool outputs, ending in a synthesized instruction-response dialogue. You grade the PROCESS of the trajectory and how well it grounds that dialogue. In this domain, ``retrieved information'' means external tool outputs.
\\\\
Score each of the following dimensions from 1 to 5 (5 = best), evaluating each dimension INDEPENDENTLY and based ONLY on the trajectory and synthesized dialogue provided. Anchors: 1 = very poor, 2 = poor, 3 = adequate, 4 = good, 5 = excellent.
\\\\
1. \texttt{evidence\_groundedness}: Are the claims and content of the synthesized dialogue supported by information the model actually retrieved through tools?\\
2. \texttt{information\_density}: Is a large proportion of the model's retrieved information relevant and useful for producing the sample?\\
3. \texttt{research\_efficiency}: Is the model efficient in using tool calls during the whole trajectory? Does it constantly repeat tool-use calls in an irrelevant manner?
\\\\
Return a STRICT JSON object and nothing else. For each dimension provide an integer ``score'' (1--5) and a one-sentence ``justification''. Use exactly these keys: \texttt{evidence\_groundedness}, \texttt{information\_density}, \texttt{research\_efficiency}.
\end{promptbox}

\vspace{0.5em}

\begin{promptbox}[Judge Prompt]
\footnotesize
\setlength{\parindent}{0pt}
\texttt{Task (synthesis spec): <SEED PROMPT>}\\
\texttt{Target language: <LANGUAGE>}
\\\\
\texttt{Trajectory:}\\
\texttt{[1] THINKING: <thinking>}\\
\texttt{[2] TOOL CALL web\_search(\{"query": "<query>"\})}\\
\texttt{[3] TOOL RESULT web\_search: <retrieved text>}
\\\\
\texttt{Synthesized dialogue:}\\
\texttt{USER: <user turn>}\\
\texttt{ASSISTANT: <assistant turn>}
\\\\
Score the trajectory and synthesized dialogue above on each rubric dimension. Return only the JSON object.
\end{promptbox}
\caption{
   \textbf{Prompts used for the LLM-as-a-judge evaluation of research trajectories.}
   The system prompt (top) defines the three scoring rubrics and the strict JSON output format, while the judge prompt (bottom) supplies the trajectory and synthesized dialogue to be scored.
}
\label{fig:judgelm_prompt}
\end{figure*}

\begin{figure*}[t]
\centering
\begin{minipage}{0.95\textwidth}
\input{figures/yoruba_sentence}
\end{minipage}
\caption{
   \textbf{Excerpt of a Yoruba research trajectory.}
   Before writing an SFT example, the teacher makes 16 separate single-sentence \texttt{expert\_translate\_text} calls (using a TranslateGemma expert), one for each sentence in the seed prompt and most of them unused in the final output.
   This pattern of tool use exemplifies the lower research efficiency we observe for low-resource languages (\S\ref{sec:research_trajectories}).
}
\label{fig:yoruba_inefficient_calls}
\end{figure*}


\end{document}